\documentclass[10pt,twocolumn,letterpaper]{article}

\usepackage[pagenumbers]{cvpr} %

\usepackage{multirow}
\usepackage{makecell}
\usepackage{tabularx}
\usepackage{colortbl}
\usepackage{mathtools}
\usepackage{bm}
\usepackage{amsthm}
\usepackage{algorithm}
\usepackage{algpseudocode}
\usepackage{pifont}
\newcommand{\cmark}{\ding{51}}

\definecolor{firstcolor}{RGB}{255,179,179}
\definecolor{secondcolor}{RGB}{255,224,179}
\definecolor{thirdcolor}{RGB}{255,255,179}
\newcommand{\first}[1]{\cellcolor{firstcolor}\textbf{#1}}
\newcommand{\second}[1]{\cellcolor{secondcolor}#1}
\newcommand{\third}[1]{\cellcolor{thirdcolor}#1}
\definecolor{gainup}{RGB}{0,140,60}
\definecolor{gaindown}{RGB}{200,30,30}
\definecolor{gainnone}{RGB}{0,0,0}
\newcommand{\gain}[2]{\textsubscript{\textcolor{#1}{#2}}}

\PassOptionsToPackage{nameinlink}{cleveref}
\AtEndPreamble{\Crefname{figure}{Fig.}{Figs.}\Crefname{table}{Tab.}{Tabs.}}

\definecolor{cvprblue}{rgb}{0.21,0.49,0.74}
\usepackage[pagebackref,breaklinks,colorlinks,allcolors=cvprblue]{hyperref}

\def\confName{CVPR}
\def\confYear{2027}

\title{VCSplat: Learning Geometry through View-Consistent Color Estimation for Feed-Forward 3D Gaussian Splatting}

\author{
Joonsik Nam$^{1}$ \hspace{0.45em}
Suwoong Yeom$^{1}$ \hspace{0.45em}
Seunggyu Choi$^{1}$ \hspace{0.45em}
Geonho Cha$^{2}$ \hspace{0.45em}
Dongyoon Wee$^{2}$ \hspace{0.45em}
Suk-Ju Kang$^{1}$\\[4pt]
$^{1}$Sogang University \qquad $^{2}$NAVER\\[4pt]
{\small \url{https://wwwjjn.github.io/VCSplat-project_page/}}
}

\begin{document}
\addtocontents{toc}{\protect\setcounter{tocdepth}{-1}}
\twocolumn[{%
\renewcommand\twocolumn[1][]{#1}%
\maketitle
\vspace{-2em}
\begin{center}
\centering
\includegraphics[width=\textwidth]{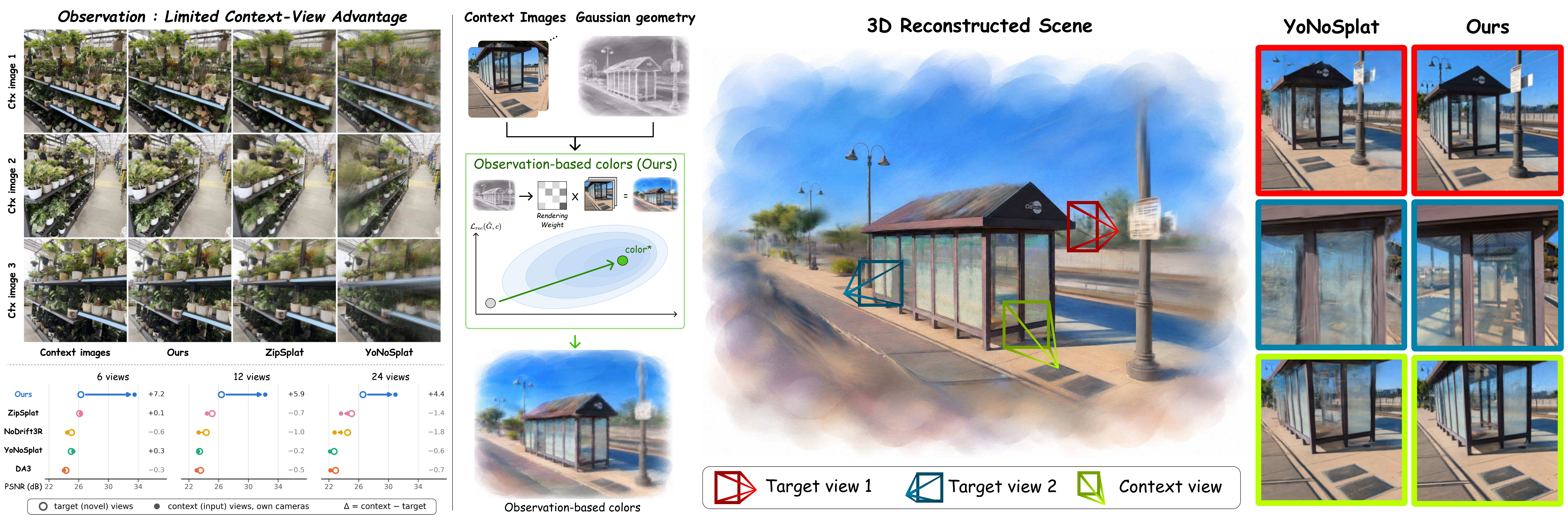}
\captionof{figure}{\textbf{Context-view reconstruction fidelity in pose-free FF-3DGS.} Despite competitive novel view synthesis performance, existing pose-free FF-3DGS methods may not faithfully reproduce their input context views (left). We address this limitation by predicting Gaussian geometry and solving colors directly from context observations through a differentiable solver (middle). This enables more faithful reconstruction of the observed views while maintaining competitive novel view synthesis performance (right).
}
\label{fig:teaser}
\end{center}%
}]
\begin{abstract}
Feed-forward 3D Gaussian Splatting (FF-3DGS) reconstructs 3D scenes from sparse images in a single forward pass. Despite recent advances, pose-free FF-3DGS methods exhibit a counterintuitive behavior in which reconstructed scenes often reproduce their input context views no better than unseen target views. We propose VCSplat, an FF-3DGS framework that predicts cameras and geometry while recovering colors through a parameter-free differentiable solver layer. Exploiting the linearity of Gaussian rendering with respect to color, this layer jointly solves for Gaussian colors from multiple context views through regularized least squares. Moreover, differentiating through this solver enables VCSplat to learn geometry while accounting for its effect on the colors that best fit the context observations. Experiments across three datasets show improved results in most evaluated settings. Our color solver also improves novel-view PSNR of existing FF-3DGS models without retraining, while learning geometry through the solver yields further gains over applying the solver to regression-trained geometry. VCSplat additionally achieves substantially improved context-view reconstruction fidelity.
\end{abstract}

\section{Introduction}
\label{sec:intro}

3D Gaussian Splatting (3DGS)~\cite{kerbl20233d} has become a widely used representation for 3D scene reconstruction, offering high visual quality with real-time rendering.
Its standard pipeline, however, optimizes every scene from scratch.
Each scene first requires camera parameters and an initial point cloud from structure-from-motion~\cite{schonberger2016sfm}, followed by a lengthy optimization process, making reconstruction computationally expensive and challenging with sparse input views.
Feed-forward 3DGS (FF-3DGS)~\cite{charatan2024pixelsplat,chen2024mvsplat,xu2025depthsplat,ye2025noposplat,jiang2025anysplat} removes this per-scene optimization.
A network trained over many scenes predicts the Gaussians of a new scene from a few context views in a single forward pass.

Recent FF-3DGS methods have made considerable progress in reconstructing 3D scenes from sparse images. Early approaches focused on posed images, improving reconstruction through multi-view geometry and depth priors~\cite{charatan2024pixelsplat,chen2024mvsplat,xu2025depthsplat}. Subsequent methods extended reconstruction to unposed images by estimating camera poses or learning pose-free scene representations~\cite{ye2025noposplat,hong2025pf3plat,huang2025spfsplat}. More recent approaches further improve reconstruction by leveraging visual geometry foundation models and refining Gaussian generation~\cite{wang2025vggt,jiang2025anysplat,lin2025da3,ye2026yonosplat,kim2026f4splat,bui2026airsplat,zipsplat}. Despite recent advances in pose-free FF-3DGS, several existing methods exhibit a counterintuitive behavior in which unseen target views are reconstructed more accurately than the input context views used to construct the 3D scene.

Multi-view 3D reconstruction seeks a shared scene representation that jointly explains the input observations and supports rendering unseen views. In pose-free FF-3DGS, the predicted Gaussian scene and context cameras together determine how these observations are reproduced. However, as shown in \cref{fig:teaser} (left), recent methods often reconstruct their input context views no more accurately than unseen target views. This observation suggests room to improve consistency between reconstructed scenes and their input observations.

To improve this consistency, we leverage the linearity of Gaussian rendering with respect to color to jointly estimate Gaussian colors from multiple context views. For fixed geometry and cameras, Gaussian rendering is linear in the color coefficients. Each rendered context pixel can therefore be expressed as a linear combination of Gaussian color coefficients, with weights determined by the geometry and cameras. By combining these relationships across multiple context views, we jointly estimate a shared set of color coefficients through regularized least squares. This formulation fits the Gaussian appearance to the context observations collectively, explicitly accounting for how the predicted geometry and cameras relate the shared scene representation to each observed view.

Building on this formulation, we introduce VCSplat, a novel pose-free FF-3DGS framework that separates Gaussian geometry prediction from color estimation. Given the context views, VCSplat predicts camera parameters and Gaussian geometry, which together define the rendering weights used for color estimation. We estimate colors by solving a geometry-conditioned regularized least-squares problem over the context observations. This process is implemented as a differentiable solver layer within the feed-forward pipeline. Moreover, we integrate the solver layer into geometry learning through implicit differentiation, encouraging the network to predict geometry for which colors fitted to context observations also explain unseen views. By coupling geometry learning with observation-based color estimation, VCSplat improves consistency between the reconstructed scene and its input observations, leading to higher-quality 3D scene reconstruction.

We evaluate VCSplat on RealEstate10K~\cite{zhou2018stereo} and DL3DV~\cite{ling2024dl3dv} with 6, 12, and 24 context views, and on ACID~\cite{liu2021infinite} for cross-dataset generalization. VCSplat achieves competitive reconstruction performance against recent FF-3DGS methods. We further demonstrate the effectiveness of our color solver by applying it to existing FF-3DGS models without retraining, consistently improving their reconstruction quality. Additional analyses show that improving consistency with context observations through color solving on existing FF-3DGS baselines leads to better 3D scene reconstruction, even with geometry and cameras held fixed. Ablations show that learning geometry through the solver yields further gains.

Our main contributions are summarized as follows:
\begin{itemize}
\item We revisit consistent 3D reconstruction in pose-free FF-3DGS and formulate geometry-conditioned color estimation as a regularized least-squares problem that jointly fits Gaussian colors to multiple context views.
\item We introduce VCSplat, a pose-free FF-3DGS framework that predicts camera parameters and Gaussian geometry, and computes colors through a differentiable solver that enables end-to-end geometry learning.
\item Across diverse datasets, VCSplat achieves improved reconstruction quality over existing pose-free FF-3DGS methods, while its color solver improves reconstruction consistency in these methods without retraining.
\end{itemize}

\begin{figure*}[t]
\centering
\includegraphics[width=\textwidth]{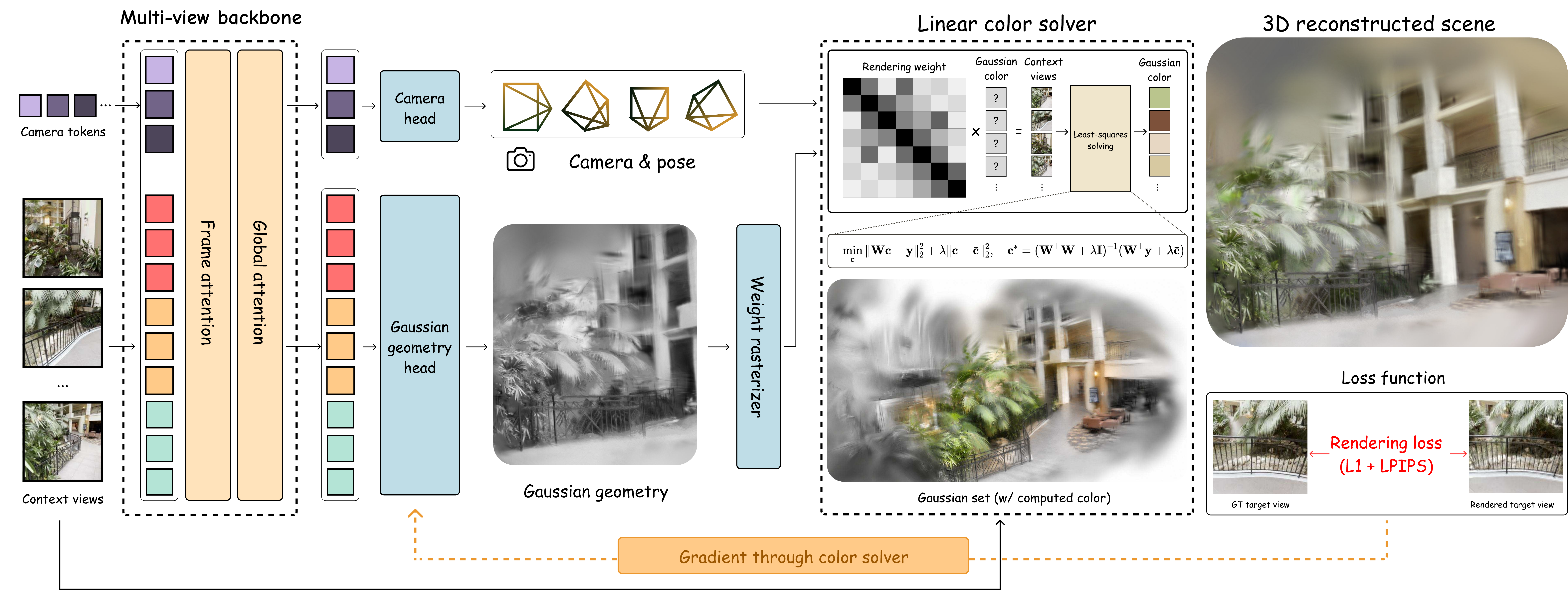}
\caption{\textbf{Overview of VCSplat.}
A multi-view backbone encodes the context views with camera tokens, and the decoder predicts the context cameras and the Gaussian geometry.
The linear color solver rasterizes the rendering weights of this geometry in the context views and computes the Gaussian colors by solving a ridge-regularized least-squares fit to the context pixels.
The solver has no learnable parameters.
The geometry is trained end to end through the solver with a rendering loss on target views.
}
\label{fig:overview}
\end{figure*}

\section{Related Work}
\label{sec:related}

\paragraph{Advances in feed-forward 3DGS.}
Early feed-forward methods take posed context views and predict pixel-aligned Gaussians using epipolar features, cost volumes, and monocular depth priors, respectively~\cite{charatan2024pixelsplat,chen2024mvsplat,xu2025depthsplat}.
Since accurate poses are often unavailable in practice, pose-free methods reconstruct Gaussians directly from unposed images, predicting them in a canonical space~\cite{ye2025noposplat} or together with the context cameras~\cite{ye2026yonosplat,sun2026nodrift3r,li2026tokensplat,zhao2026structsplat}.
To improve geometry and camera estimation, recent pose-free methods~\cite{jiang2025anysplat,ye2026yonosplat,bui2026airsplat} build on visual geometry foundation models pretrained on large-scale data, such as CroCo~\cite{weinzaepfel2022croco}, DUSt3R~\cite{wang2024dust3r}, MASt3R~\cite{leroy2024mast3r}, VGGT~\cite{wang2025vggt}, VGGT-$\Omega$~\cite{wang2026vggtomega}, $\pi^3$~\cite{wang2026pi3}, MapAnything~\cite{keetha2026mapanything}, and Depth Anything 3~\cite{lin2025da3}.
Since pixel-aligned Gaussians grow with the number of context views, other methods reduce redundant Gaussians through voxel-based merging or adaptive allocation, lowering memory and rendering cost~\cite{jiang2025anysplat,kim2026f4splat,zipsplat,an2026c3g,moreau2026offthegrid,zhang2026anchorsplat,itkin2026globalsplat}.
These advances improve geometry estimation, camera alignment, and representation efficiency, while the Gaussian colors are still regressed by the network from image features.
In contrast, our work focuses on consistency between reconstructed scenes and their input observations.
Building on the linearity of Gaussian rendering, we integrate a joint least-squares color solve over the context views into pose-free FF-3DGS and differentiate through the solver to learn geometry.

\paragraph{Differentiable optimization layers.}
Differentiable optimization layers define the output of a layer as the solution of an optimization problem and backpropagate through it by implicit differentiation~\cite{amos2017optnet,agrawal2019cvxpylayers,bai2019deq,gould2022ddn,blondel2022implicit}.
In computer vision, such layers have been used for robust model fitting~\cite{brachmann2017dsac}, point cloud registration~\cite{choy2020dgr}, and pose estimation~\cite{chen2022epropnp}, and Theseus~\cite{pineda2022theseus} provides differentiable nonlinear least squares for vision and robotics.
We bring this formulation to FF-3DGS through the linearity of Gaussian rendering in the colors, solving for the colors by linear least squares over the context views.

\section{Method}
\label{sec:method}

Given $N$ unposed and uncalibrated context images, pose-free FF-3DGS predicts the context cameras $\mathcal{V}$ and a set of 3D Gaussians~\cite{kerbl20233d}, from which novel views can be rendered using a differentiable rasterizer~\cite{ye2025gsplat}.
We introduce VCSplat, a pose-free FF-3DGS framework that separates Gaussian geometry prediction from color estimation and jointly solves for Gaussian colors across context views to improve 3D reconstruction quality.

\paragraph{Overview.}
\Cref{fig:overview} illustrates the overall pipeline.
A multi-view backbone predicts the context cameras and Gaussian geometry.
Given these predictions, a parameter-free differentiable solver layer computes Gaussian colors by fitting the rendered scene to the context observations through a regularized least-squares problem (\cref{sec:solve}).
The resulting colors are used to render target views, and the network is trained end to end through the solver using a target-view reconstruction loss (\cref{sec:train}).
\subsection{Preliminaries}
\label{sec:prelim}

\paragraph{3D Gaussian Splatting (3DGS).}
3DGS~\cite{kerbl20233d} represents a scene with a set of $M$ Gaussian primitives.
We denote the Gaussian geometry by
$\mathcal{G} = \{(\boldsymbol{\mu}_i, \mathbf{s}_i, \mathbf{q}_i, o_i)\}_{i=1}^{M}$,
consisting of Gaussian positions, scales, rotations, and opacities.
Each Gaussian also has color coefficients $\mathbf{c}_i$, the spherical harmonics (SH) coefficients of its view-dependent color.
A pixel $p$ is rendered by alpha compositing the Gaussians that cover it in depth order,
\begin{equation}
\hat{I}(p) = \sum_{i} w_i(p)\, \Phi(\mathbf{d}_i)^{\top} \mathbf{c}_i,
\label{eq:render}
\end{equation}
where the blending weight $w_i(p)$ depends only on the geometry and the camera, and $\Phi(\mathbf{d}_i)$ is the SH basis evaluated at the viewing direction $\mathbf{d}_i$ of Gaussian $i$.

\paragraph{Linearity in color.}
For fixed Gaussian geometry $\mathcal{G}$ and context cameras $\mathcal{V}$, both the blending weights and SH basis values are independent of the color coefficients, making the rendering linear in color.
To preserve this property, we omit the per-Gaussian color clamping used in the original 3DGS.
Stacking the rendered pixels across all context views, after accounting for color-independent terms, gives
\begin{equation}
\hat{\mathbf{y}} = \mathbf{W}(\mathcal{G}, \mathcal{V})\, \mathbf{c} ,
\label{eq:linear}
\end{equation}
where $\mathbf c$ concatenates the SH coefficients of all Gaussians and $\mathbf W$ contains the geometry-dependent rendering weights.
The same rendering weight matrix is applied independently to each RGB channel.

This linearity provides a way to estimate Gaussian colors directly from the observed context views for a given geometry and camera configuration. By jointly fitting a shared set of color coefficients across multiple views, the reconstructed scene can better explain its input observations. We leverage this property to promote consistency between the reconstructed 3D scene and its input observations.

\subsection{Geometry-Conditioned Color Solving}
\label{sec:solve}

\paragraph{Color estimation as least squares.}
Given the predicted geometry $\mathcal{G}$ and context cameras $\mathcal{V}$, we solve for a single set of Gaussian colors that jointly explains the observed context views.
Let $\mathbf{y}$ stack the observed pixels of all context views, with the color-independent terms subtracted as in \cref{eq:linear}.
We seek color coefficients that best explain the observed context views. To account for the limited viewing-direction coverage of sparse context views, we regularize the color coefficients toward a prior $\bar{\mathbf{c}}$:
\begin{equation}
\mathbf{c}^{*}(\mathcal{G}) = \operatorname*{arg\,min}_{\mathbf{c}} \, \lVert \mathbf{W}\mathbf{c} - \mathbf{y} \rVert_2^2 + \lambda \lVert \mathbf{c} - \bar{\mathbf{c}} \rVert_2^2.
\label{eq:ls}
\end{equation}
For $\bar{\mathbf{c}}$, we initialize the DC coefficient of each Gaussian from the observed color of its source pixel and set all higher-band coefficients to zero. The resulting regularized least-squares problem leads to the following normal equations:
\begin{equation}
(\mathbf{W}^{\top}\mathbf{W} + \lambda \mathbf{I})\, \mathbf{c}^{*} = \mathbf{W}^{\top}\mathbf{y} + \lambda \bar{\mathbf{c}},
\label{eq:normal}
\end{equation}
which we write as $\mathbf{A}\mathbf{c}^{*} = \mathbf{b}$.
The matrix $\mathbf{A}$ captures the contributions of individual Gaussians to the context pixels and their interactions through overlapping projections.
The vector $\mathbf{b}$ aggregates the observed context colors weighted by the Gaussian contributions, together with the prior.
For $\lambda > 0$, $\mathbf{A}$ is symmetric positive definite, ensuring a unique regularized color solution for any predicted geometry.

\paragraph{Solving with PCG.}
Explicitly constructing or inverting $\mathbf{A}$ is computationally expensive due to the large number of Gaussian color coefficients.
Instead, we approximately solve \cref{eq:normal} using preconditioned conjugate gradients (PCG), requiring only matrix-vector products with $\mathbf{A}$.
The product $\mathbf{W}\mathbf{v}$ corresponds to rendering the coefficients $\mathbf{v}$ into the context views, while $\mathbf{W}^{\top}\mathbf{v}$ can be computed through the backward pass of the gsplat rasterizer~\cite{ye2025gsplat}.
We perform a fixed number $T$ of PCG iterations initialized from $\bar{\mathbf{c}}$, using a block-Jacobi preconditioner that inverts each Gaussian's $16 \times 16$ diagonal block of $\mathbf{A}$.
We scale $\lambda$ by the mean diagonal entry of $\mathbf{W}^{\top}\mathbf{W}$ to reduce sensitivity to the number of context pixels and the scene's opacity distribution.
The solver introduces no learnable parameters, uses the same procedure during training and inference, and has computational cost linear in the number of Gaussian-pixel pairs for fixed $T$ and SH degree.
It can therefore also be applied to existing FF-3DGS models without retraining.

\begin{figure}[t]
\centering
\includegraphics[width=\linewidth]{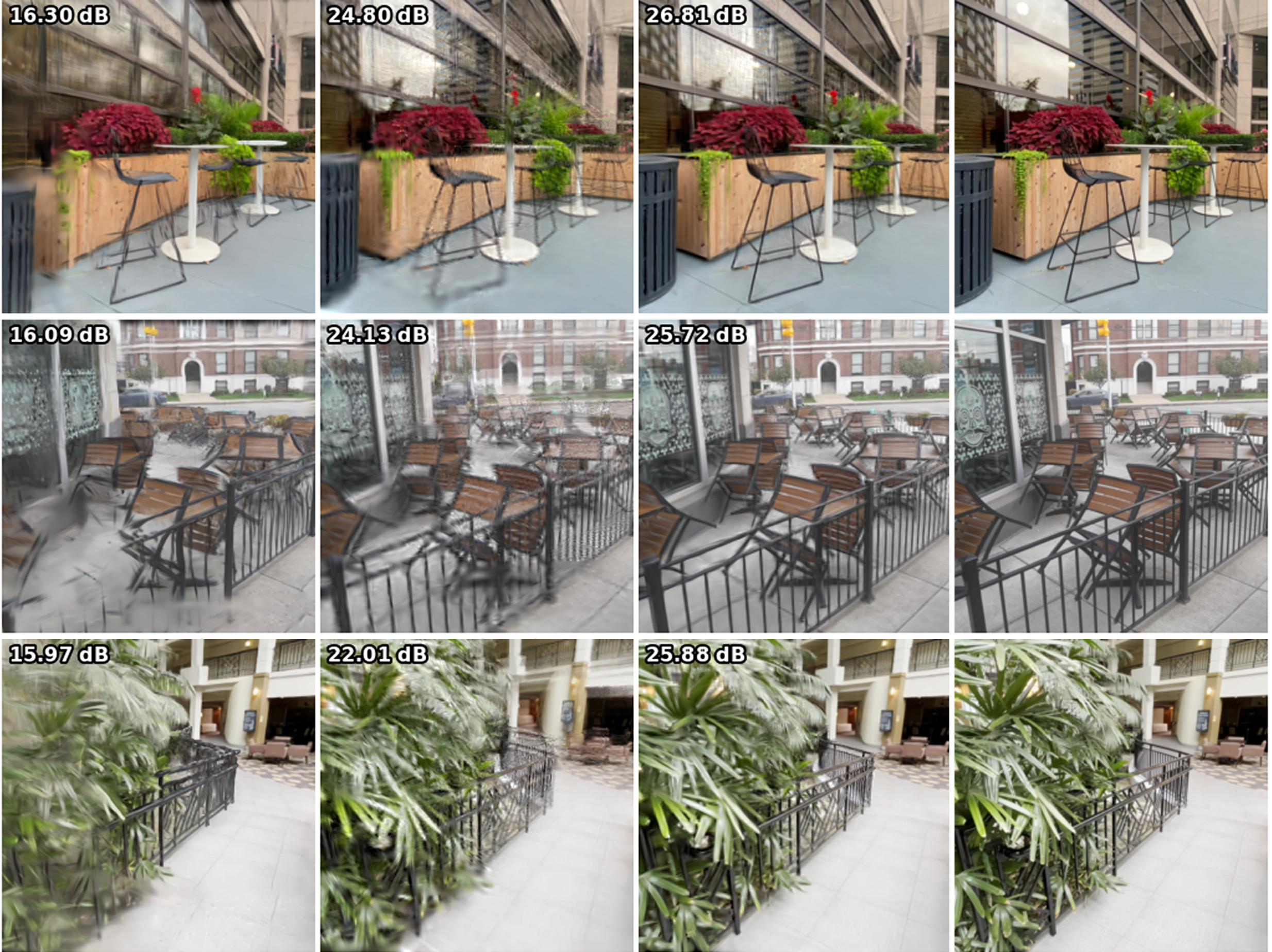}\\[1pt]
\setlength{\tabcolsep}{0pt}
\begin{tabular*}{\linewidth}{@{}*{4}{>{\centering\arraybackslash}p{0.25\linewidth}}@{}}
{\scriptsize (a) Regressed} & {\scriptsize (b) (a) + Solve} & {\scriptsize (c) VCSplat (Ours)} & {\scriptsize GT} \\
\end{tabular*}
\caption{\textbf{Effect of differentiable color solving on geometry learning.}
(a) Colors predicted by a regression head.
(b) Colors solved using the same geometry as (a).
(c) VCSplat, whose geometry is learned through differentiable color solving.
The number in each image indicates the target-view PSNR.
}
\label{fig:solver}
\end{figure}

\subsection{Differentiable Geometry Learning}
\label{sec:train}

\paragraph{Gradient through the solve.}
We render target views using the colors $\mathbf{c}^{*}$ solved from the context observations and compute a reconstruction loss $\ell$ against the target images.
Since $\mathbf{c}^{*}$ depends on the predicted geometry, the gradient with respect to $\mathcal{G}$ has two paths,
\begin{equation}
\frac{d\ell}{d\mathcal{G}} = \frac{\partial \ell}{\partial \mathcal{G}}\Big|_{\mathbf{c}^{*}} + \frac{\partial \ell}{\partial \mathbf{c}^{*}} \frac{\partial \mathbf{c}^{*}}{\partial \mathcal{G}}.
\label{eq:total}
\end{equation}
The first term captures the direct effect of geometry on target-view rendering with the colors held fixed.
The second term accounts for how changes in geometry affect the colors recovered from the context views.
The same decomposition applies to the context cameras $\mathcal{V}$.

We compute the second term by implicitly differentiating the normal equations in \cref{eq:normal}.
Rather than explicitly computing the Jacobian $\partial \mathbf{c}^{*}/\partial \mathcal{G}$,
we introduce an auxiliary adjoint variable $\mathbf{z}$, defined by
\begin{equation}
\mathbf{A}\,\mathbf{z} = \Big(\frac{\partial \ell}{\partial \mathbf{c}^{*}}\Big)^{\!\top},
\label{eq:adjoint_main}
\end{equation}
which we solve using PCG with the same matrix $\mathbf{A}$ as in the forward color solve.
When $\lambda$ and $\bar{\mathbf{c}}$ are treated as constants during differentiation, the implicit gradient becomes
\begin{equation}
\frac{\partial \ell}{\partial \mathbf{c}^{*}} \frac{\partial \mathbf{c}^{*}}{\partial \mathcal{G}}
= -\frac{\partial}{\partial \mathcal{G}} \Big[ (\mathbf{W}\mathbf{z})^{\top} (\mathbf{W}\mathbf{c}^{*} - \mathbf{y}) \Big],
\label{eq:implicit_main}
\end{equation}
where $\mathbf{z}$ and $\mathbf{c}^{*}$ are held fixed in the derivative.
Here, $\mathbf{W}\mathbf{z}$ projects the adjoint variables into the context views, while $\mathbf{W}\mathbf{c}^{*}-\mathbf{y}$ represents the residual of the context-view color fit.
This requires one additional PCG solve and two context renders.
Since both $\mathbf{c}^{*}$ and $\mathbf{z}$ are computed using a fixed number of PCG iterations, the resulting gradient approximates implicit differentiation at the exact minimizer.
While colors are estimated from context views, the reconstruction loss is evaluated on target views. Implicit differentiation allows geometry learning to account for how changes in geometry affect the estimated colors and target-view reconstruction. \Cref{fig:solver}(c) illustrates the benefit of this approach.

\paragraph{Architecture.}
We build on DA3-Giant~\cite{lin2025da3}.
Blocks 0--12 are kept frozen, and blocks 13--39, where the camera token enters, are adapted with DoRA~\cite{liu2024dora} (rank 16) on all attention and MLP projections.
The camera decoder is trained, and the depth head is frozen.
The Gaussian decoder follows ZipSplat~\cite{zipsplat}.
Tokens from layers 19, 29, and 39 and an RGB patch embedding are merged by per-source MLPs and refined by cross-attention to each layer, after which an MLP head predicts 49 Gaussians per patch.
The head outputs only the geometry, predicting the position as a depth offset from the DA3 depth together with the scale, rotation, and opacity.

\paragraph{Training loss.}
For a target image $I$ and its rendering $\hat{I}$ with the solved colors, the rendering loss is
\begin{equation}
\mathcal{L}_{\mathrm{render}}(\hat{I}, I) = \lVert \hat{I} - I \rVert_1 + \beta\, \mathrm{LPIPS}(\hat{I}, I).
\label{eq:render_loss}
\end{equation}
We add an auxiliary loss that encourages the geometry to explain target views using only view-independent colors.
Specifically, we solve \cref{eq:ls} using only the DC coefficients, with all higher-band SH coefficients fixed
to zero.
We denote the resulting target-view rendering by $\hat{I}_{\mathrm{DC}}$.
Gradients propagate to the geometry through the same implicit differentiation as the main solve.
For the context cameras, we use a pose loss $\mathcal{L}_{\mathrm{pose}}$ between the predicted and ground-truth cameras.
The total training loss is 
\begin{equation}
\mathcal{L} = \mathcal{L}_{\mathrm{render}}(\hat{I}, I) + \mathcal{L}_{\mathrm{render}}(\hat{I}_{\mathrm{DC}}, I) + \mathcal{L}_{\mathrm{pose}}.
\label{eq:loss}
\end{equation}
Because the colors are computed from the context views and evaluated on the target views, this objective encourages the network to predict geometry for which colors jointly fitted to context observations also explain target views.

\begin{table*}[t]
\centering
\small
\setlength{\tabcolsep}{2.5pt}
\caption{\textbf{Pose-free novel view synthesis on RealEstate10K and DL3DV with 6, 12, and 24 context views.} For PSNR, SSIM, and LPIPS, the \colorbox{firstcolor}{\textbf{best}}, \colorbox{secondcolor}{second}, and \colorbox{thirdcolor}{third} results are shaded. $^\dagger$Not trained on DL3DV. Since F4Splat releases no DL3DV checkpoint, we evaluate its RealEstate10K 24-view checkpoint. %
}
\label{tab:nvs}
\begin{tabularx}{\textwidth}{c l *{12}{>{\centering\arraybackslash}X}}
\toprule
& & \multicolumn{4}{c}{6 views} & \multicolumn{4}{c}{12 views} & \multicolumn{4}{c}{24 views} \\
\cmidrule(lr){3-6} \cmidrule(lr){7-10} \cmidrule(lr){11-14}
& Method & \#GS & PSNR$\uparrow$ & SSIM$\uparrow$ & LPIPS$\downarrow$ & \#GS & PSNR$\uparrow$ & SSIM$\uparrow$ & LPIPS$\downarrow$ & \#GS & PSNR$\uparrow$ & SSIM$\uparrow$ & LPIPS$\downarrow$ \\
\midrule
\multirow{6}{*}{\rotatebox[origin=c]{90}{\textbf{RealEstate10K}}} & DA3~\cite{lin2025da3} & 1.52M & 22.05 & 0.781 & 0.202 & 3.05M & 22.98 & 0.811 & 0.178 & 6.10M & 23.40 & 0.822 & 0.172 \\
 & YoNoSplat~\cite{ye2026yonosplat} & 216K & \third{25.93} & \third{0.865} & \second{0.137} & 398K & \third{27.15} & \third{0.890} & \third{0.117} & 716K & \third{27.71} & \third{0.902} & \third{0.108} \\
 & F4Splat$^\dagger$~\cite{kim2026f4splat} & 393K & 23.43 & 0.792 & 0.190 & 786K & 24.23 & 0.816 & 0.168 & 1.57M & 24.44 & 0.821 & 0.162 \\
 & NoDrift3R~\cite{sun2026nodrift3r} & 301K & 25.09 & 0.851 & 0.142 & 602K & 26.29 & 0.880 & 0.119 & 1.20M & 26.89 & 0.893 & 0.110 \\
 & ZipSplat~\cite{zipsplat} & 62K & \first{27.69} & \second{0.883} & \first{0.121} & 124K & \second{29.27} & \second{0.909} & \first{0.099} & 249K & \second{29.96} & \second{0.920} & \second{0.090} \\
 & \textbf{VCSplat (Ours)} & 95K & \second{27.42} & \first{0.884} & \third{0.138} & 191K & \first{30.77} & \first{0.928} & \second{0.101} & 381K & \first{32.47} & \first{0.946} & \first{0.086} \\
\midrule
\multirow{6}{*}{\rotatebox[origin=c]{90}{\textbf{DL3DV}}} & DA3~\cite{lin2025da3} & 1.52M & 24.30 & 0.817 & 0.150 & 3.05M & 23.56 & 0.792 & 0.169 & 6.10M & 22.90 & 0.772 & 0.186 \\
 & YoNoSplat~\cite{ye2026yonosplat} & 212K & 24.99 & 0.816 & 0.150 & 360K & 23.43 & 0.767 & 0.193 & 616K & 22.70 & 0.743 & 0.215 \\
 & F4Splat$^\dagger$~\cite{kim2026f4splat} & 393K & 22.22 & 0.709 & 0.217 & 786K & 18.08 & 0.513 & 0.397 & 1.57M & 16.80 & 0.459 & 0.442 \\
 & NoDrift3R~\cite{sun2026nodrift3r} & 301K & \third{25.04} & \third{0.824} & \second{0.139} & 602K & \third{24.33} & \third{0.795} & \second{0.154} & 1.20M & \third{24.51} & \third{0.798} & \second{0.153} \\
 & ZipSplat~\cite{zipsplat} & 62K & \second{26.12} & \second{0.835} & \first{0.131} & 124K & \second{25.12} & \second{0.802} & \first{0.151} & 249K & \second{25.05} & \second{0.804} & \first{0.151} \\
 & \textbf{VCSplat (Ours)} & 95K & \first{26.30} & \first{0.845} & \third{0.142} & 191K & \first{26.37} & \first{0.835} & \third{0.156} & 381K & \first{26.58} & \first{0.845} & \third{0.155} \\
\bottomrule
\end{tabularx}
\end{table*}

\begin{table*}[t]
\centering
\small
\setlength{\tabcolsep}{2.5pt}
\caption{\textbf{Cross-dataset generalization on ACID with 8, 16, and 24 context views.} For PSNR, SSIM, and LPIPS, the \colorbox{firstcolor}{\textbf{best}}, \colorbox{secondcolor}{second}, and \colorbox{thirdcolor}{third} results are shaded. %
}
\label{tab:xdata}
\begin{tabularx}{\textwidth}{l *{12}{>{\centering\arraybackslash}X}}
\toprule
& \multicolumn{4}{c}{8 views} & \multicolumn{4}{c}{16 views} & \multicolumn{4}{c}{24 views} \\
\cmidrule(lr){2-5} \cmidrule(lr){6-9} \cmidrule(lr){10-13}
Method & \#GS & PSNR$\uparrow$ & SSIM$\uparrow$ & LPIPS$\downarrow$ & \#GS & PSNR$\uparrow$ & SSIM$\uparrow$ & LPIPS$\downarrow$ & \#GS & PSNR$\uparrow$ & SSIM$\uparrow$ & LPIPS$\downarrow$ \\
\midrule
DA3~\cite{lin2025da3} & 2.03M & 22.67 & 0.667 & 0.293 & 4.06M & 23.09 & 0.680 & 0.284 & 6.10M & 23.36 & 0.691 & 0.277 \\
YoNoSplat~\cite{ye2026yonosplat} & 276K & \third{27.32} & 0.811 & 0.180 & 505K & \third{28.11} & \third{0.836} & 0.164 & 716K & \third{28.38} & \third{0.843} & 0.160 \\
F4Splat~\cite{kim2026f4splat} & 524K & 25.95 & 0.777 & 0.195 & 1.05M & 26.38 & 0.792 & 0.186 & 1.57M & 26.48 & 0.797 & 0.183 \\
NoDrift3R~\cite{sun2026nodrift3r} & 401K & 26.80 & \third{0.812} & \second{0.171} & 803K & 27.76 & \second{0.838} & \second{0.153} & 1.20M & 28.14 & \second{0.849} & \second{0.147} \\
ZipSplat~\cite{zipsplat} & 83K & \second{28.02} & \second{0.815} & \first{0.167} & 166K & \second{28.70} & 0.835 & \third{0.153} & 249K & \second{28.95} & 0.842 & \third{0.148} \\
\textbf{VCSplat (Ours)} & 127K & \first{28.95} & \first{0.840} & \third{0.174} & 254K & \first{30.87} & \first{0.877} & \first{0.149} & 381K & \first{31.60} & \first{0.890} & \first{0.141} \\
\bottomrule
\end{tabularx}
\end{table*}

\section{Experiments}
\label{sec:experiments}

\begin{figure*}[t]
\centering
\includegraphics[width=\textwidth]{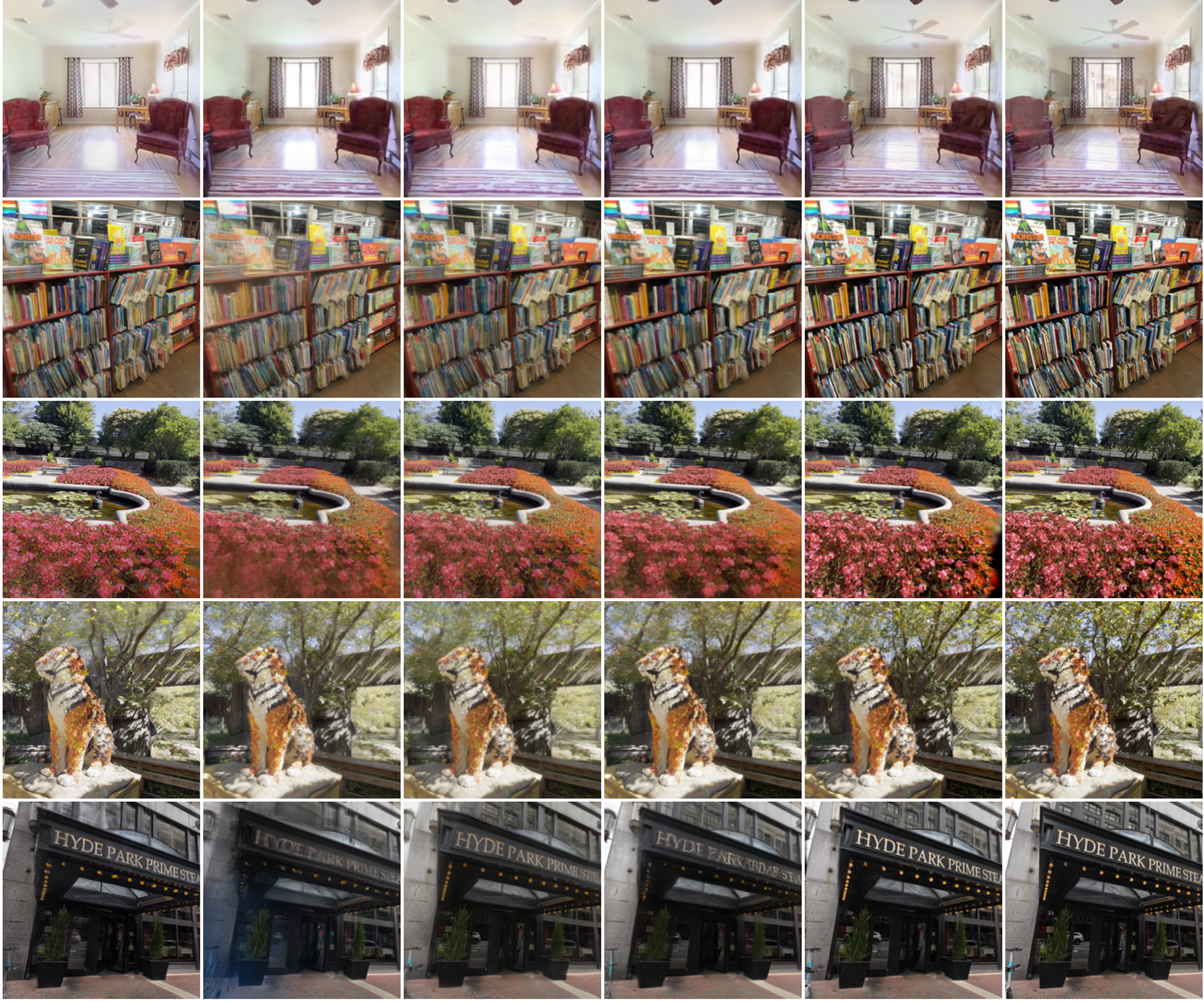}\\[1pt]
{\setlength{\tabcolsep}{0pt}%
\begin{tabular*}{\textwidth}{@{}*{6}{>{\centering\arraybackslash}p{0.166667\textwidth}}@{}}
 {\footnotesize DA3~\cite{lin2025da3}} & {\footnotesize YoNoSplat~\cite{ye2026yonosplat}} & {\footnotesize NoDrift3R~\cite{sun2026nodrift3r}} & {\footnotesize ZipSplat~\cite{zipsplat}} & {\footnotesize VCSplat (Ours)} & {\footnotesize GT}\\
\end{tabular*}}
\caption{\textbf{Qualitative comparison of novel view synthesis on evaluation datasets.}
}
\label{fig:qualitative}
\end{figure*}

\subsection{Experimental Settings}
\label{sec:settings}

\paragraph{Datasets.}
We train VCSplat on RealEstate10K~\cite{zhou2018stereo} and DL3DV~\cite{ling2024dl3dv}, sampling both datasets equally at a resolution of $252 \times 252$.
We evaluate on 1,600 RealEstate10K test scenes and 140 DL3DV benchmark scenes with 6, 12, and 24 context views.
For RealEstate10K, we adopt the 6-view index of YoNoSplat~\cite{ye2026yonosplat} and construct the 12- and 24-view indices by uniformly adding context views within the same frame range while preserving the scenes and target views.
For DL3DV, we follow the evaluation indices of YoNoSplat.
We further evaluate cross-dataset generalization on 249 ACID~\cite{liu2021infinite} test scenes with 8, 16, and 24 context views, following F4Splat~\cite{kim2026f4splat}.

\paragraph{Baselines.}
We compare VCSplat with five recent pose-free FF-3DGS methods, including Depth Anything 3 (DA3)~\cite{lin2025da3}, YoNoSplat~\cite{ye2026yonosplat}, F4Splat~\cite{kim2026f4splat}, NoDrift3R~\cite{sun2026nodrift3r}, and ZipSplat~\cite{zipsplat}.
For all baselines, we use the publicly released checkpoints without test-time optimization.
In the plug-and-play setting (\cref{sec:analysis}), we retain the geometry predicted by each baseline and replace its Gaussian colors with those computed by our solver, without retraining.

\paragraph{Evaluation metrics.}
We report PSNR, SSIM, and LPIPS~\cite{zhang2018lpips} on the target views, together with the number of Gaussians (\#GS) that each model produces.
Following prior pose-free work~\cite{ye2025noposplat}, the ground-truth target poses of all methods are mapped into the frame of the predicted context cameras by a Sim(3) alignment and refined with Levenberg--Marquardt on a photometric least-squares objective.
Each baseline uses its official input resolution, and all target views are rendered and evaluated at $252 \times 252$.
All evaluations are conducted on a single NVIDIA RTX 4090 GPU.

\paragraph{Implementation details.}
\label{sec:impl}
We solve SH coefficients up to degree 3 with $\lambda=0.1$.
We use $T = 16$ PCG iterations for all solves during training and inference, including the plug-and-play evaluation.
We set $\beta=0.5$ in \cref{eq:render_loss}.
We train for 30K iterations using AdamW with an initial learning rate of $3\times10^{-4}$ and cosine decay, applying 0.1 times this rate to the DoRA adapters.
Each iteration samples 2--24 context views and 4 target views following ZipSplat~\cite{zipsplat}.
Ground-truth cameras are provided in 20\% of training iterations to support posed inputs.
Training takes approximately three days on four NVIDIA RTX 4090 GPUs.

\subsection{Experimental Results}
\label{sec:results}

\paragraph{Multi-view reconstruction.}
\Cref{tab:nvs} compares VCSplat with recent pose-free FF-3DGS methods on RealEstate10K and DL3DV.
VCSplat achieves the highest PSNR and SSIM in most settings, with its advantage becoming more pronounced as the number of context views increases.
Notably, on DL3DV, existing methods generally exhibit declining PSNR with additional context views, whereas VCSplat maintains or improves its PSNR.
These results suggest that our geometry-conditioned color solving helps VCSplat benefit from additional context observations by improving consistency between the reconstructed scene and its input observations.
\Cref{fig:qualitative} presents qualitative comparisons between VCSplat and the baselines. VCSplat better preserves fine details.

\paragraph{Cross-dataset generalization.}
\Cref{tab:xdata} evaluates VCSplat and existing methods on ACID without additional training.
VCSplat achieves the highest PSNR and SSIM across all context-view settings, with larger improvements as the number of views increases.
This trend mirrors the results on RealEstate10K and DL3DV, suggesting that the benefits of incorporating additional context observations extend beyond the training domains.
Our solver estimates colors directly from each test scene's observations, enabling scene-specific appearance estimation without additional training.

\begin{figure}[t]
\centering
\includegraphics[width=\linewidth]{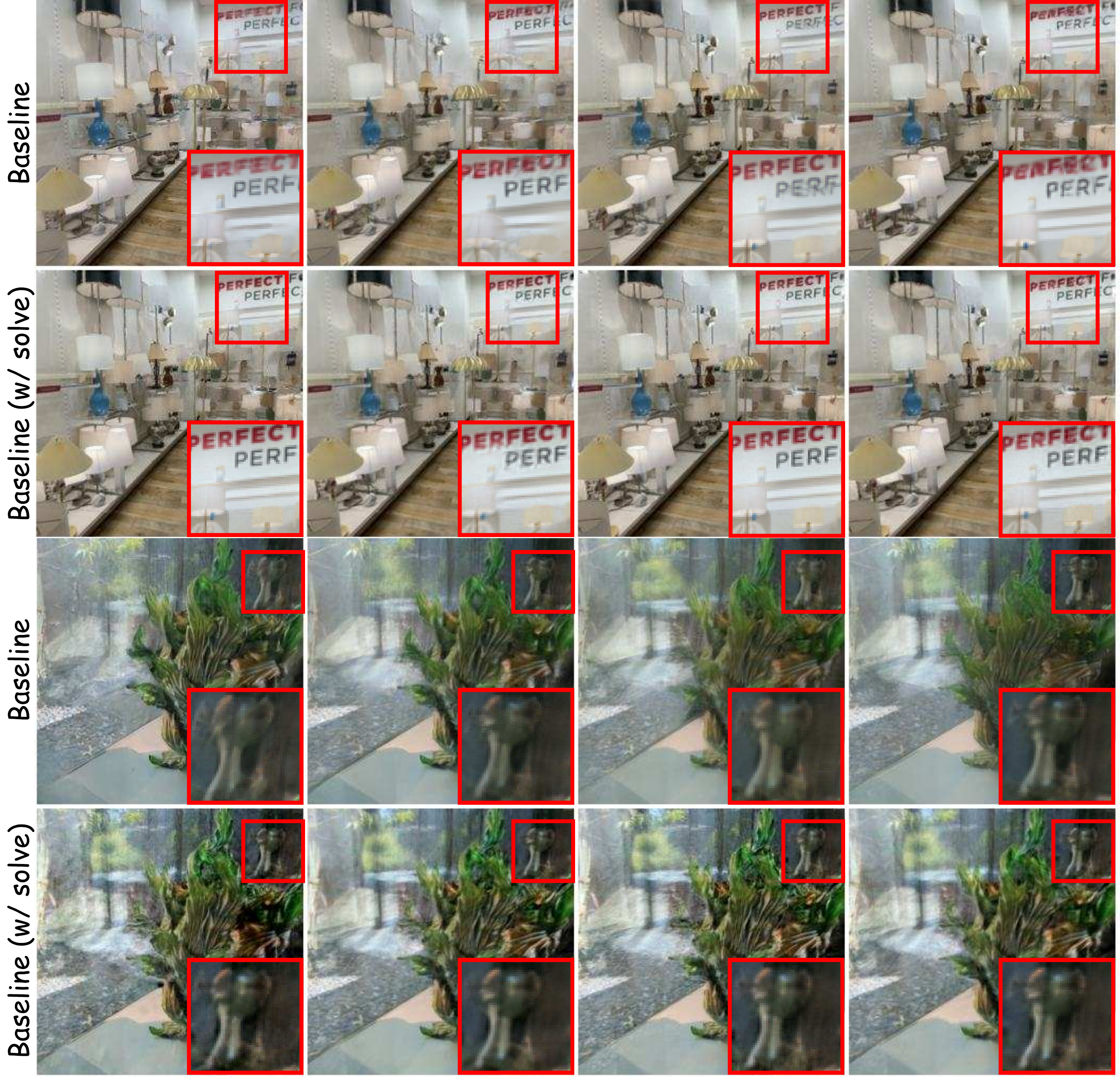}\\[1pt]
\makebox[0.25\linewidth]{\footnotesize DA3~\cite{lin2025da3}}\makebox[0.25\linewidth]{\footnotesize YoNoSplat~\cite{ye2026yonosplat}}\makebox[0.25\linewidth]{\footnotesize NoDrift3R~\cite{sun2026nodrift3r}}\makebox[0.25\linewidth]{\footnotesize ZipSplat~\cite{zipsplat}}
\caption{\textbf{Qualitative results of plug-and-play color solving.} In each pair of rows, the upper row shows the baseline renderings, and the lower row shows renderings with our color solver.
}
\label{fig:plug_qual}
\centering
\captionof{table}{
\textbf{Analysis on DL3DV.}
Ctx. indicates evaluation on context views.
Sol. indicates colors estimated by our solver.
}
\label{tab:plug}
\footnotesize
\setlength{\tabcolsep}{1pt}
\begin{tabularx}{\columnwidth}{l cc *{4}{>{\centering\arraybackslash}X}}
\toprule
& & & \multicolumn{2}{c}{6 views}
      & \multicolumn{2}{c}{24 views} \\
\cmidrule(lr){4-5} \cmidrule(lr){6-7}
Method & Ctx. & Sol.
& PSNR$\uparrow$ & LPIPS$\downarrow$
& PSNR$\uparrow$ & LPIPS$\downarrow$ \\
\midrule

DA3~\cite{lin2025da3}
& & &
24.30 & 0.150 & 22.90 & 0.186 \\
& $\checkmark$ & &
24.02 & 0.139 & 22.21 & 0.187 \\
& & $\checkmark$ &
27.21\gain{gainup}{+2.91} &
0.129\gain{gainup}{-.021} &
27.59\gain{gainup}{+4.69} &
0.134\gain{gainup}{-.052} \\
& $\checkmark$ & $\checkmark$ &
44.06\gain{gainup}{+20.04} & 0.012\gain{gainup}{-.127} & 39.30\gain{gainup}{+17.09} & 0.024\gain{gainup}{-.163} \\
\arrayrulecolor{gray!35}\midrule\arrayrulecolor{black}

YoNoSplat~\cite{ye2026yonosplat}
& & &
24.99 & 0.150 & 22.70 & 0.215 \\
& $\checkmark$ & &
25.28 & 0.133 & 22.15 & 0.215 \\
& & $\checkmark$ &
27.12\gain{gainup}{+2.13} &
0.139\gain{gainup}{-.011} &
26.85\gain{gainup}{+4.15} &
0.166\gain{gainup}{-.049} \\
& $\checkmark$ & $\checkmark$ &
35.72\gain{gainup}{+10.44} & 0.060\gain{gainup}{-.073} & 31.99\gain{gainup}{+9.84} & 0.104\gain{gainup}{-.111} \\
\arrayrulecolor{gray!35}\midrule\arrayrulecolor{black}

F4Splat$^\dagger$~\cite{kim2026f4splat}
& & &
22.22 & 0.217 & 16.80 & 0.442 \\
& $\checkmark$ & &
20.63 & 0.245 & 17.02 & 0.425 \\
& & $\checkmark$ &
24.77\gain{gainup}{+2.55} &
0.195\gain{gainup}{-.022} &
18.67\gain{gainup}{+1.87} &
0.415\gain{gainup}{-.027} \\
& $\checkmark$ & $\checkmark$ &
36.18\gain{gainup}{+15.55} & 0.047\gain{gainup}{-.198} & 28.60\gain{gainup}{+11.58} & 0.177\gain{gainup}{-.248} \\
\arrayrulecolor{gray!35}\midrule\arrayrulecolor{black}

NoDrift3R~\cite{sun2026nodrift3r}
& & &
25.04 & 0.139 & 24.51 & 0.153 \\
& $\checkmark$ & &
24.46 & 0.117 & 22.76 & 0.163 \\
& & $\checkmark$ &
26.32\gain{gainup}{+1.28} &
0.149\gain{gaindown}{+.010} &
27.02\gain{gainup}{+2.51} &
0.141\gain{gainup}{-.012} \\
& $\checkmark$ & $\checkmark$ &
40.01\gain{gainup}{+15.55} & 0.023\gain{gainup}{-.094} & 37.45\gain{gainup}{+14.69} & 0.036\gain{gainup}{-.127} \\
\arrayrulecolor{gray!35}\midrule\arrayrulecolor{black}

ZipSplat~\cite{zipsplat}
& & &
26.12 & 0.131 & 25.05 & 0.151 \\
& $\checkmark$ & &
26.27 & 0.120 & 23.63 & 0.163 \\
& & $\checkmark$ &
27.57\gain{gainup}{+1.45} &
0.134\gain{gaindown}{+.003} &
27.82\gain{gainup}{+2.77} &
0.145\gain{gainup}{-.006} \\
& $\checkmark$ & $\checkmark$ &
33.06\gain{gainup}{+6.79} & 0.083\gain{gainup}{-.037} & 31.33\gain{gainup}{+7.70} & 0.105\gain{gainup}{-.058} \\
\arrayrulecolor{gray!35}\midrule\arrayrulecolor{black}

\textbf{VCSplat (Ours)}
& & $\checkmark$ &
26.30 & 0.142 & 26.58 & 0.155 \\
& $\checkmark$ & $\checkmark$ &
33.51 & 0.069 & 30.95 & 0.099 \\

\bottomrule
\end{tabularx}
\end{figure}

\subsection{Analysis}
\label{sec:analysis}

\paragraph{Context-view reconstruction.}
We evaluate how well reconstructed scenes explain their input observations by rendering them from the predicted context cameras.
This provides a direct check of consistency between the predicted scene-camera configuration and the observations used to construct it.
As shown in \cref{tab:plug}, existing pose-free FF-3DGS methods often reproduce context views with quality comparable to, or worse than, that of unseen target views.
VCSplat achieves substantially higher context-view reconstruction fidelity than the original baselines, showing improved agreement with the input observations alongside its novel-view reconstruction performance.

\paragraph{Effect of view-consistent color estimation.}
To investigate the room for improvement identified above, we replace the predicted Gaussian colors of existing methods with jointly solved colors while keeping geometry and cameras fixed.
This improves context-view and target-view reconstruction across evaluated baselines.
The substantial context-view gains show that the predicted geometry and cameras already support much closer fits to the observations than those obtained with the original color predictions.
\Cref{fig:plug_qual} illustrates this effect visually.
Clearer textures and finer details emerge after color solving without changing the underlying Gaussian geometry.

These results confirm that existing FF-3DGS methods leave substantial room for improvement in reproducing context observations, as identified in this work. The accompanying target-view gains show that addressing this gap benefits not only the reconstruction of observed views but also that of unseen views. Furthermore, the consistent improvements across different baselines indicate that this benefit is not confined to the architecture or training procedure of VCSplat.

\subsection{Ablation Study}
\paragraph{Solve versus regression training.}
VCSplat differs from a regression model in two ways, computing the colors by the solve and training the geometry through it.
\Cref{tab:ablation} examines these two effects using the same decoder at the same training budget.
Applying the solver to regression-trained geometry improves target-view PSNR on both datasets.
More importantly, learning geometry through the solver further improves both PSNR and LPIPS compared with applying the solver to regression-trained geometry.
This comparison demonstrates the additional benefit of incorporating color solving into training.
It supports our design of learning geometry while accounting for how it affects the colors recovered from context observations and the resulting target-view reconstruction.
Since our solver depends on the estimated cameras, we also evaluate (c) with ground-truth cameras.
VCSplat performs comparably with ground-truth cameras, indicating robustness to pose estimation errors, and benefits from accurate poses on DL3DV with 24 views.
Further analysis is in the supplementary material.

\paragraph{Accuracy and cost of the solve.}
Since $\mathbf{A}$ is too large to invert directly, the solve obtains $\mathbf{c}^{*}$ iteratively with PCG and stops after a fixed number $T$ of iterations.
The colors approach $\mathbf{c}^{*}$ as $T$ grows, while each iteration adds one render and one backward pass over the context views.
$T$ thus decides both the accuracy and the cost of the solve.
\Cref{tab:cg} varies $T$ at inference to choose its value.
The quality rises over the first iterations and saturates at 16 iterations, suggesting that PCG has nearly converged.
With 32 iterations, PSNR changes by at most 0.04 dB, while the latency grows by up to 1.7 times.
We therefore use $T = 16$ at inference.

\begin{table}[t]
\centering
\caption{\textbf{Ablation study on solve versus regression training}, with the same decoder and the same training budget of 30K iterations.
}
\label{tab:ablation}
\footnotesize
\setlength{\tabcolsep}{0.5pt}
\begin{tabular*}{\linewidth}{@{\extracolsep{\fill}} l c cccccc}
\toprule
& \multirow{1.75}{*}{\makecell{Color}} & \multicolumn{3}{c}{6 views} & \multicolumn{3}{c}{24 views} \\
\cmidrule(lr){3-5} \cmidrule(lr){6-8}
Training & Solve & PSNR$\uparrow$ & SSIM$\uparrow$ & LPIPS$\downarrow$ & PSNR$\uparrow$ & SSIM$\uparrow$ & LPIPS$\downarrow$ \\
\midrule
\rowcolor{gray!10} \multicolumn{8}{l}{\textit{RealEstate10K}} \\
(a) Reg. & & 24.55 & 0.840 & 0.156 & 25.70 & 0.871 & 0.129 \\
(b) Reg. & \cmark & 25.88 & 0.846 & 0.171 & 29.70 & 0.909 & 0.131 \\
(c) Sol. (Ours) & \cmark & \textbf{27.42} & \textbf{0.884} & \textbf{0.138} & \textbf{32.47} & \textbf{0.946} & \textbf{0.086} \\
\qquad w/ GT Pose & \cmark & 27.00 & 0.881 & \textbf{0.138} & 32.10 & 0.941 & 0.089 \\
\midrule
\rowcolor{gray!10} \multicolumn{8}{l}{\textit{DL3DV}} \\
(a) Reg. & & 22.89 & 0.754 & 0.187 & 21.55 & 0.703 & 0.224 \\
(b) Reg. & \cmark & 24.11 & 0.779 & 0.205 & 24.91 & 0.793 & 0.202 \\
(c) Sol. (Ours) & \cmark & \textbf{26.30} & 0.845 & \textbf{0.142} & 26.58 & 0.845 & 0.155 \\
\qquad w/ GT Pose & \cmark & 26.29 & \textbf{0.847} & 0.144 & \textbf{27.28} & \textbf{0.868} & \textbf{0.139} \\
\bottomrule
\end{tabular*}
\vspace{3mm}
\centering
\caption{\textbf{Ablation study on the accuracy and cost of the color solver} with different numbers of PCG iterations at inference on DL3DV. “Reg.” denotes the regression-trained model in \cref{tab:ablation}(a), which uses directly regressed Gaussian colors without the color solver.
Lat. denotes the measured wall-clock time of the PCG solve in seconds.
}
\label{tab:cg}
\footnotesize
\setlength{\tabcolsep}{2.5pt}
\begin{tabular*}{\columnwidth}{@{\extracolsep{\fill}} c cccc cccc}
\toprule
& \multicolumn{4}{c}{6 views} & \multicolumn{4}{c}{24 views} \\
\cmidrule(lr){2-5} \cmidrule(lr){6-9}
$T$ & PSNR$\uparrow$ & SSIM$\uparrow$ & LPIPS$\downarrow$ & Lat. & PSNR$\uparrow$ & SSIM$\uparrow$ & LPIPS$\downarrow$ & Lat. \\
\midrule
Reg. & 22.89 & 0.754 & 0.187 & -- & 21.55 & 0.703 & 0.224 & -- \\ %
\midrule
4  & 25.70 & 0.829 & 0.177 & 0.02 & 25.57 & 0.816 & 0.204 & 0.16 \\
8  & 26.14 & 0.842 & 0.154 & 0.03 & 26.26 & 0.837 & 0.173 & 0.22 \\
16 & \textbf{26.30} & \textbf{0.845} & 0.142 & 0.04 & 26.58 & \textbf{0.845} & 0.155 & 0.33 \\
32 & 26.29 & 0.844 & \textbf{0.140} & 0.06 & \textbf{26.62} & 0.844 & \textbf{0.152} & 0.57 \\

\bottomrule
\end{tabular*}
\end{table}

\section{Conclusion}
\label{sec:conclusion}

We revisited consistency between reconstructed scenes and their input observations in pose-free FF-3DGS.
To improve this consistency, we introduced VCSplat, which exploits the linearity of Gaussian rendering in color to jointly estimate Gaussian colors from multiple context views.
We formulated this estimation as a regularized least-squares problem and made the solve differentiable, enabling end-to-end geometry learning through the computed colors.
Experiments across diverse datasets demonstrated that VCSplat achieves higher-quality 3D reconstruction, as reflected in improved novel view synthesis performance.
Furthermore, our color solver improved the rendering quality of existing methods without retraining, while ablations showed further gains from learning geometry through the solver.
These findings highlight the value of explicitly incorporating context observations into both color estimation and geometry learning for feed-forward 3D reconstruction.

\section{LLM Usage Statement}
We used OpenAI’s ChatGPT (GPT) and Anthropic’s Claude only in an assistive capacity, namely to edit or refine content originally produced by the authors. This applied to writing and editing text (language, restructuring, and prose). All substantive intellectual contributions were made by the authors.
{
    \small
    \bibliographystyle{ieeenat_fullname}
    \bibliography{main}
}

\clearpage
\setcounter{section}{0}
\renewcommand{\thesection}{\Alph{section}}
\renewcommand{\theHsection}{supp.\Alph{section}}
\addtocontents{toc}{\protect\setcounter{tocdepth}{2}}
\onecolumn
\begin{center}
\Large
\textbf{\thetitle}\\
\vspace{0.5em}Supplementary Material\\
\vspace{1.0em}
\end{center}
\tableofcontents
\clearpage
\twocolumn[{\begin{center}
\small
\captionof{table}{Training conditions of the color solve.
The rows marked GT cameras use ground-truth cameras as input and at the targets without LM alignment, as in Sec.~4.4 of the main paper.
The other rows follow the protocol of Sec.~4.1 of the main paper.
}
\label{tab:supp_train_cond}
\setlength{\tabcolsep}{3pt}
\begin{tabular*}{\textwidth}{@{\extracolsep{\fill}} l ccccccccc}
\toprule
& \multicolumn{3}{c}{6 views} & \multicolumn{3}{c}{12 views} & \multicolumn{3}{c}{24 views} \\
\cmidrule(lr){2-4} \cmidrule(lr){5-7} \cmidrule(lr){8-10}
Training & PSNR$\uparrow$ & SSIM$\uparrow$ & LPIPS$\downarrow$ & PSNR$\uparrow$ & SSIM$\uparrow$ & LPIPS$\downarrow$ & PSNR$\uparrow$ & SSIM$\uparrow$ & LPIPS$\downarrow$ \\
\midrule
\rowcolor{gray!10}\multicolumn{10}{l}{\textit{RealEstate10K (1,600 scenes)}} \\
(a) Regression & 24.55 & 0.840 & 0.156 & 25.58 & 0.867 & 0.134 & 25.70 & 0.871 & 0.129 \\
(b) Regression + solve at inference & 25.88 & 0.846 & 0.171 & 28.53 & 0.893 & 0.141 & 29.70 & 0.909 & 0.131 \\
(c) Solve, stop-gradient & 23.35 & 0.744 & 0.303 & 24.70 & 0.771 & 0.292 & 24.96 & 0.778 & 0.293 \\
(d) Solve (ours) & 27.42 & 0.884 & 0.138 & 30.77 & 0.928 & 0.101 & 32.47 & 0.946 & 0.086 \\
\cmidrule{1-10}
(d) Solve (ours), GT cameras & 27.00 & 0.881 & 0.138 & 30.35 & 0.924 & 0.104 & 32.10 & 0.941 & 0.089 \\
(e) Frozen DA3, GT-camera training, GT cameras & 26.53 & 0.870 & 0.147 & 29.74 & 0.914 & 0.113 & 31.39 & 0.934 & 0.098 \\
\midrule
\rowcolor{gray!10}\multicolumn{10}{l}{\textit{DL3DV (140 scenes)}} \\
(a) Regression & 22.89 & 0.754 & 0.187 & 21.86 & 0.716 & 0.215 & 21.55 & 0.703 & 0.224 \\
(b) Regression + solve at inference & 24.11 & 0.779 & 0.205 & 24.98 & 0.793 & 0.194 & 24.91 & 0.793 & 0.202 \\
(c) Solve, stop-gradient & 22.99 & 0.724 & 0.288 & 22.39 & 0.701 & 0.308 & 22.51 & 0.706 & 0.311 \\
(d) Solve (ours) & 26.30 & 0.845 & 0.142 & 26.37 & 0.835 & 0.156 & 26.58 & 0.845 & 0.155 \\
\cmidrule{1-10}
(d) Solve (ours), GT cameras & 26.29 & 0.847 & 0.144 & 26.86 & 0.854 & 0.145 & 27.28 & 0.868 & 0.139 \\
(e) Frozen DA3, GT-camera training, GT cameras & 26.08 & 0.840 & 0.150 & 26.57 & 0.844 & 0.153 & 26.98 & 0.860 & 0.147 \\
\bottomrule
\end{tabular*}
\end{center}
\vspace{0.5em}
}]
\renewcommand{\thesection}{\Alph{section}}

\section{Additional Analysis}
\label{sec:supp_analysis}

\subsection{Differentiable Solver Training}
\label{sec:supp_train}

\Cref{tab:supp_train_cond} examines whether solving the colors at inference and differentiating through the solve during training each contribute to novel-view reconstruction.
It extends the ablation study in Sec.~4.4 of the main paper with 12 views and two more training conditions.
All models use the same decoder, 30K training iterations, and $252\times252$ images.
Rows (a), (b), and (d) are the models (a), (b), and (c) of that study.
In (e), DA3 is kept frozen, and ground-truth cameras are given as input in every training iteration.
It is otherwise the same as (d), which fine-tunes DA3.
Since the predicted cameras of (e) would be those of DA3, we evaluate (e) only with ground-truth cameras.

From (a) to (b), applying the solve at inference to the geometry of the regression model raises the target PSNR on both datasets at every number of views.
Model (c) uses the same forward solve as (d) during training, but no gradient flows through the solve.
The target rendering loss still updates the geometry in (c), but each update treats the colors solved from the current geometry as constants.
Full training (d) also accounts for the fact that the colors re-estimated from the context views change when the geometry changes.
Model (d) outperforms (c) in all three metrics on both datasets at every number of views.
This difference indicates that accounting for this dependency helps novel-view reconstruction.
The frozen-DA3 model (e) stays below ours although both use ground-truth cameras, which suggests that fine-tuning the backbone through the solve improves the geometry beyond the cameras.
On DL3DV, ground-truth cameras improve our model more as the number of views grows.
This suggests that errors in the predicted cameras limit our results with many views, although the two protocols differ in LM alignment and the ground-truth-camera rows are lower on RealEstate10K.
\begin{figure}[]
\centering
\includegraphics[width=\linewidth]{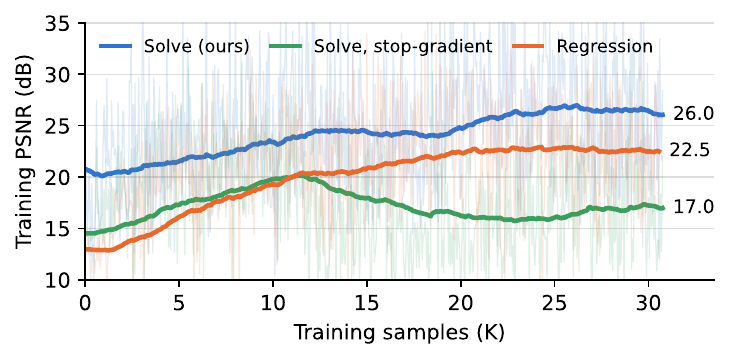}
\caption{Regression, solve with stop-gradient, and solve training (ours) with the same decoder.
The plot shows the training PSNR.
}
\label{fig:curves}
\end{figure}

As supporting material for this analysis, \cref{fig:curves} shows the training curves of the regression, stop-gradient, and full solve training with the same decoder.
The stop-gradient model first improves along with the regression model but then declines, while full training keeps improving.
Training without differentiating through the solve therefore makes early progress that does not last.

\begin{table*}[t]
\centering
\footnotesize
\caption{Solve settings at inference on DL3DV (140 scenes) with the highest solved SH degree (SH) and $\lambda$.
We report PSNR, SSIM, and LPIPS on the target views and on the context views re-rendered at the predicted cameras.
The shaded row is the default setting, as in Sec.~4.2 of the main paper.
The best target results are in bold and the best context results are underlined.
}
\label{tab:supp_sh_lambda}
\setlength{\tabcolsep}{3pt}
\begin{tabularx}{\textwidth}{cc *{12}{>{\centering\arraybackslash}X}}
\toprule
& & \multicolumn{6}{c}{6 views} & \multicolumn{6}{c}{24 views} \\
\cmidrule(lr){3-8} \cmidrule(lr){9-14}
& & \multicolumn{3}{c}{Target} & \multicolumn{3}{c}{Context} & \multicolumn{3}{c}{Target} & \multicolumn{3}{c}{Context} \\
\cmidrule(lr){3-5} \cmidrule(lr){6-8} \cmidrule(lr){9-11} \cmidrule(lr){12-14}
SH & $\lambda$ & PSNR$\uparrow$ & SSIM$\uparrow$ & LPIPS$\downarrow$ & PSNR$\uparrow$ & SSIM$\uparrow$ & LPIPS$\downarrow$ & PSNR$\uparrow$ & SSIM$\uparrow$ & LPIPS$\downarrow$ & PSNR$\uparrow$ & SSIM$\uparrow$ & LPIPS$\downarrow$ \\
\midrule
3 & 0.01 & 26.16 & 0.841 & 0.144 & \underline{34.85} & \underline{0.966} & \underline{0.059} & 26.45 & 0.842 & 0.156 & \underline{32.26} & \underline{0.946} & \underline{0.086} \\
\rowcolor{cvprblue!15}3 & 0.1 & \textbf{26.30} & \textbf{0.845} & \textbf{0.142} & 33.51 & 0.957 & 0.069 & \textbf{26.58} & \textbf{0.845} & \textbf{0.155} & 30.95 & 0.933 & 0.099 \\
3 & 1 & 26.13 & 0.843 & 0.149 & 31.51 & 0.938 & 0.090 & 26.43 & 0.841 & 0.160 & 29.43 & 0.912 & 0.118 \\
\midrule
2 & 0.01 & 26.19 & 0.842 & 0.144 & 33.93 & 0.960 & 0.066 & 26.41 & 0.839 & 0.160 & 31.14 & 0.934 & 0.099 \\
2 & 0.1 & 26.17 & 0.843 & 0.145 & 32.45 & 0.948 & 0.079 & 26.40 & 0.839 & 0.161 & 29.94 & 0.919 & 0.113 \\
2 & 1 & 25.84 & 0.836 & 0.156 & 30.27 & 0.923 & 0.105 & 26.04 & 0.832 & 0.170 & 28.33 & 0.892 & 0.136 \\
\midrule
1 & 0.01 & 26.06 & 0.839 & 0.149 & 32.49 & 0.947 & 0.080 & 26.13 & 0.831 & 0.171 & 29.59 & 0.912 & 0.122 \\
1 & 0.1 & 25.86 & 0.835 & 0.154 & 30.88 & 0.931 & 0.096 & 25.96 & 0.827 & 0.174 & 28.50 & 0.894 & 0.136 \\
1 & 1 & 25.34 & 0.824 & 0.170 & 28.66 & 0.899 & 0.127 & 25.37 & 0.814 & 0.189 & 26.89 & 0.861 & 0.162 \\
\midrule
0 & 0.01 & 24.97 & 0.805 & 0.185 & 28.77 & 0.894 & 0.136 & 24.59 & 0.777 & 0.227 & 26.18 & 0.832 & 0.200 \\
0 & 0.1 & 24.96 & 0.809 & 0.181 & 28.07 & 0.886 & 0.139 & 24.56 & 0.782 & 0.220 & 25.83 & 0.828 & 0.197 \\
0 & 1 & 24.40 & 0.798 & 0.195 & 26.40 & 0.854 & 0.165 & 23.92 & 0.771 & 0.228 & 24.61 & 0.800 & 0.212 \\
\midrule
\multicolumn{2}{l}{Copy} & 22.19 & 0.727 & 0.252 & 22.89 & 0.757 & 0.235 & 20.90 & 0.672 & 0.296 & 20.95 & 0.680 & 0.290 \\
\bottomrule
\end{tabularx}
\end{table*}

\subsection{Solver Configuration Analysis}
\label{sec:supp_solvercfg}
\Cref{tab:supp_sh_lambda} is a hyperparameter analysis of the solve and asks whether fitting the context views more closely also improves the target views.
The highest solved SH degree and $\lambda$ set the number of unknowns and the regularization of the linear system, and thus its conditioning.
We vary only the solve at inference, with the highest solved SH degree (0--3) and $\lambda$ (0.01, 0.1, and 1).
The model is the final model, trained with SH degree 3 and $\lambda=0.1$, and is evaluated on DL3DV with the protocol of Sec.~4.1 of the main paper.
The geometry is therefore the same for every setting of a scene.
Context metrics are measured on the input views re-rendered at the predicted cameras, and target metrics on the novel views.
The copy row skips the solve and gives each Gaussian the color of the pixel it was placed from, with zero higher-order SH coefficients.

\paragraph{Solving colors from multiple observations.}
Both Copy and degree-0 SH assign a single, view-independent color to each Gaussian.
Copy uses the color of the source pixel from which each Gaussian was placed.
The DC solve instead jointly estimates all Gaussian colors so that their weighted contributions reproduce the observed context pixels.
At $\lambda=0.01$, this raises target PSNR over Copy by 2.78~dB with 6 views and 3.69~dB with 24 views.
Thus, even with one color per Gaussian, fitting the colors jointly across context views improves reconstruction at unseen views.

\paragraph{View-dependent color.}
Higher-order SH coefficients allow each Gaussian's color to vary with viewing direction.
At the same $\lambda=0.01$, increasing the SH degree from 0 to 3 further improves target PSNR by 1.19~dB with 6 views and 1.86~dB with 24 views.
The larger gain with 24 views is consistent with additional observations providing stronger constraints on how color varies with viewing direction.

\paragraph{Context fit and target accuracy.}
Degree-3 SH with $\lambda=0.01$ gives the best context PSNR, SSIM, and LPIPS with both 6 and 24 views.
Our default configuration gives the best target results on all three metrics at both view counts.
We observe the same ordering in target PSNR with 12 views (26.37 versus 26.29~dB), and $\lambda=0.01$ again gives a closer context fit.
One possible explanation is that the extra flexibility lets the fitted colors absorb small geometry or camera errors in the observed views.
A reconstruction should reproduce its input observations, but how much of a further improvement in context fit carries over to novel views is a separate question.

\section{Implementation Details}
\label{sec:supp_impl}

\subsection{Color Solver}
\label{sec:supp_pcg}

\begin{algorithm}[t]
\caption{CUDA implementation of the block-preconditioned color solver.}
\label{alg:supp_solver}
\begin{algorithmic}[1]
\Require Gaussians $\mathcal{G}$, context cameras, pixels $\mathbf{y}$, prior $\bar{\mathbf{c}}$, effective regularization weight $\lambda$ (scaled as in Sec.~3.2 of the main paper), iterations $T$
\Ensure Colors $\mathbf{c}$
\State Project $\mathcal{G}$ and build the tile lists as in gsplat
\State Prune tile-Gaussian pairs that reach no pixel of their tile
\State Store contributing pixel indices and blending weights for each Gaussian
\State Define $\mathbf{A} = \mathbf{W}^{\top}\mathbf{W} + \lambda\mathbf{I}$ and compute $\mathbf{b} = \mathbf{W}^{\top}\mathbf{y} + \lambda\bar{\mathbf{c}}$
\State $\mathbf{P} \gets \operatorname{blockdiag}(\mathbf{A}_{11}^{-1}, \ldots, \mathbf{A}_{NN}^{-1})$ \Comment{$16\times16$ blocks for degree-3 SH}
\State $\mathbf{c} \gets \bar{\mathbf{c}}$, $\mathbf{r} \gets \mathbf{b} - \mathbf{A}\mathbf{c}$, $\mathbf{s} \gets \mathbf{P}\mathbf{r}$, $\mathbf{p} \gets \mathbf{s}$
\For{$t = 1, \dots, T$}
\State $\mathbf{u} \gets \mathbf{W}\mathbf{p}$ \Comment{per-pixel loop}
\State $\mathbf{q} \gets \mathbf{W}^{\top}\mathbf{u} + \lambda\mathbf{p}$ \Comment{per-Gaussian gather}
\State $\alpha \gets \mathbf{r}^{\top}\mathbf{s} / \max(\mathbf{p}^{\top}\mathbf{q}, \epsilon)$
\State $\mathbf{c} \gets \mathbf{c} + \alpha\mathbf{p}$, $\mathbf{r}' \gets \mathbf{r} - \alpha\mathbf{q}$, $\mathbf{s}' \gets \mathbf{P}\mathbf{r}'$
\State $\mathbf{p} \gets \mathbf{s}' + \big(\mathbf{r}'^{\top}\mathbf{s}' / \max(\mathbf{r}^{\top}\mathbf{s}, \epsilon)\big)\,\mathbf{p}$, $\mathbf{r} \gets \mathbf{r}'$, $\mathbf{s} \gets \mathbf{s}'$
\EndFor
\State \Return $\mathbf{c}$
\end{algorithmic}
\end{algorithm}

\begin{figure*}[t]
\centering
\includegraphics[width=\textwidth]{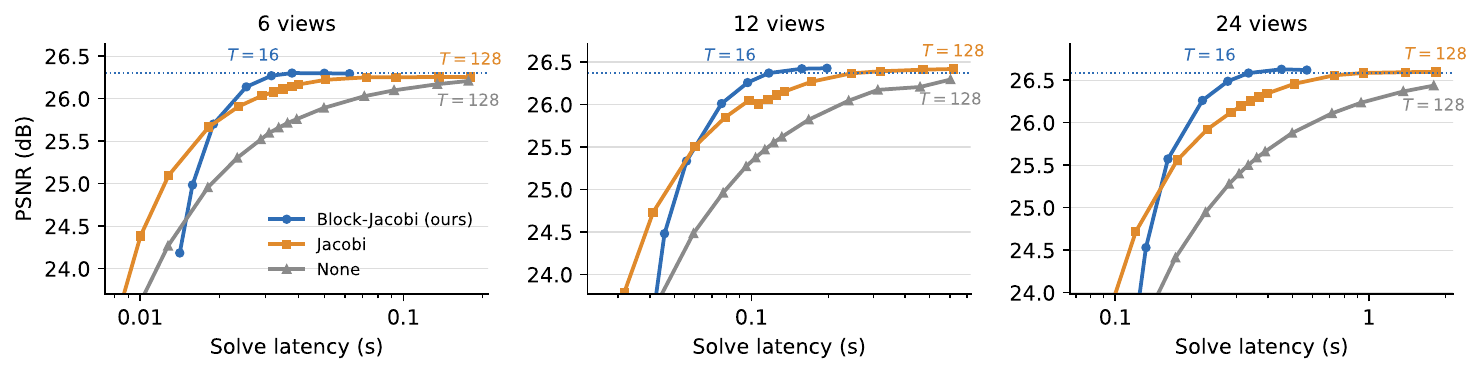}
\caption{PSNR versus solve latency of block-Jacobi, Jacobi, and no preconditioning (None) on DL3DV as the number of PCG iterations $T$ grows.
Each marker is one value of $T$, and the dotted line marks block-Jacobi with $T=16$ (ours).
}
\label{fig:supp_pcg_latency}
\end{figure*}

\begin{table}[t]
\centering
\footnotesize
\caption{Block-Jacobi, Jacobi, and no preconditioning (None) of the color solve on DL3DV at equal solve latency.
Jacobi and None run the number of iterations $T$ whose solve latency matches block-Jacobi with $T=16$ (ours).
Mem. is the extra GPU memory for the solver, taken as the maximum over the 140 test scenes, and latency is the mean solve time over the same scenes on one RTX 4090.
}
\label{tab:supp_precond}
\setlength{\tabcolsep}{1.5pt}
\begin{tabular*}{\columnwidth}{@{\extracolsep{\fill}} l cccccc}
\toprule
& & \multicolumn{3}{c}{Rendering} & \multicolumn{2}{c}{Efficiency} \\
\cmidrule(lr){3-5} \cmidrule(lr){6-7}
Precond. & $T$ & PSNR$\uparrow$ & SSIM$\uparrow$ & LPIPS$\downarrow$ & Mem. (GB) & Latency (s) \\
\midrule
\rowcolor{gray!10}\multicolumn{7}{l}{\textit{6 views (95K Gaussians)}} \\
None & 23 & 25.74 & 0.832 & 0.162 & 0.41 & 0.04 \\
Jacobi & 22 & 26.14 & 0.841 & 0.146 & 0.43 & 0.04 \\
Block-Jacobi & 16 & \textbf{26.30} & \textbf{0.845} & \textbf{0.142} & 0.60 & 0.04 \\
\midrule
\rowcolor{gray!10}\multicolumn{7}{l}{\textit{12 views (191K Gaussians)}} \\
None & 21 & 25.51 & 0.817 & 0.185 & 1.00 & 0.12 \\
Jacobi & 20 & 26.06 & 0.828 & 0.165 & 1.05 & 0.12 \\
Block-Jacobi & 16 & \textbf{26.37} & \textbf{0.835} & \textbf{0.156} & 1.20 & 0.12 \\
\midrule
\rowcolor{gray!10}\multicolumn{7}{l}{\textit{24 views (381K Gaussians)}} \\
None & 20 & 25.50 & 0.815 & 0.192 & 2.54 & 0.33 \\
Jacobi & 20 & 26.25 & 0.835 & 0.166 & 2.63 & 0.34 \\
Block-Jacobi & 16 & \textbf{26.58} & \textbf{0.845} & \textbf{0.155} & 2.78 & 0.33 \\
\bottomrule
\end{tabular*}
\end{table}

This subsection gives the implementation of the solver in Sec.~3.2 of the main paper.

\paragraph{Implementation.}
We compute the products with $\mathbf{W}$ and $\mathbf{W}^{\top}$ with custom CUDA kernels on gsplat's projection and tile lists, without forming a dense $\mathbf{W}$ (\cref{alg:supp_solver}).
$\mathbf{W}\mathbf{v}$ follows gsplat's per-pixel forward loop, and $\mathbf{W}^{\top}\mathbf{y}$ gathers from the pixel indices and blending weights stored per Gaussian, so neither needs atomic additions.
The three color channels share $\mathbf{A}$ and are solved as one system with a fixed number $T$ of PCG iterations.
The block-Jacobi preconditioner needs 42--45\% fewer iterations than the Jacobi preconditioner to reach a relative residual of $10^{-2}$, averaged over 8 scenes, and we use it from training iteration 10K onward and at evaluation.
Each block-Jacobi iteration costs more than a Jacobi iteration, so \cref{fig:supp_pcg_latency} and \cref{tab:supp_precond} compare the preconditioners at equal solve latency.
Once the solve is near convergence, block-Jacobi gives the best target views at a given latency, and the gap grows with the number of views.
Jacobi and no preconditioning run more iterations in the same time but do not reach the quality of block-Jacobi, and Jacobi needs about two to three times the latency of block-Jacobi to match it with 12 and 24 views.
Block-Jacobi uses more memory than the other two because it stores the diagonal blocks.

\begin{table*}[t]
\centering
\footnotesize
\caption{Plug-and-play color solve on RealEstate10K (1,600 scenes) with 6 and 24 context views, in the setting of Sec.~4.3 of the main paper. Each baseline keeps its geometry and cameras, and the row below it replaces only its colors with our solve. Target views are LM-aligned. Context views are re-rendered at each method's own predicted cameras without alignment.}
\label{tab:supp_plug_re10k}
\setlength{\tabcolsep}{3pt}
\begin{tabular*}{\textwidth}{@{\extracolsep{\fill}} l cccc cccc}
\toprule
& \multicolumn{4}{c}{Target views} & \multicolumn{4}{c}{Context views} \\
\cmidrule(lr){2-5} \cmidrule(lr){6-9}
& \multicolumn{2}{c}{6 views} & \multicolumn{2}{c}{24 views} & \multicolumn{2}{c}{6 views} & \multicolumn{2}{c}{24 views} \\
\cmidrule(lr){2-3} \cmidrule(lr){4-5} \cmidrule(lr){6-7} \cmidrule(lr){8-9}
Method & PSNR$\uparrow$ & LPIPS$\downarrow$ & PSNR$\uparrow$ & LPIPS$\downarrow$ & PSNR$\uparrow$ & LPIPS$\downarrow$ & PSNR$\uparrow$ & LPIPS$\downarrow$ \\
\midrule
DA3~\cite{lin2025da3} & 22.05 & 0.202 & 23.40 & 0.172 & 21.66 & 0.195 & 22.50 & 0.181 \\
\quad + color solve & 25.91\gain{gainup}{+3.86} & 0.183\gain{gainup}{-.019} & 29.20\gain{gainup}{+5.80} & 0.136\gain{gainup}{-.036} & 40.37\gain{gainup}{+18.71} & 0.033\gain{gainup}{-.162} & 33.43\gain{gainup}{+10.93} & 0.078\gain{gainup}{-.103} \\
\arrayrulecolor{gray!35}\midrule\arrayrulecolor{black}
YoNoSplat~\cite{ye2026yonosplat} & 25.93 & 0.137 & 27.71 & 0.108 & 25.22 & 0.125 & 25.67 & 0.122 \\
\quad + color solve & 26.97\gain{gainup}{+1.04} & 0.150\gain{gaindown}{+.013} & 30.44\gain{gainup}{+2.73} & 0.115\gain{gaindown}{+.007} & 36.74\gain{gainup}{+11.52} & 0.054\gain{gainup}{-.071} & 32.16\gain{gainup}{+6.49} & 0.085\gain{gainup}{-.037} \\
\arrayrulecolor{gray!35}\midrule\arrayrulecolor{black}
F4Splat$^\dagger$~\cite{kim2026f4splat} & 23.43 & 0.190 & 24.44 & 0.162 & 21.94 & 0.192 & 22.23 & 0.186 \\
\quad + color solve & 25.58\gain{gainup}{+2.15} & 0.210\gain{gaindown}{+.020} & 30.14\gain{gainup}{+5.70} & 0.145\gain{gainup}{-.017} & 36.63\gain{gainup}{+14.69} & 0.054\gain{gainup}{-.137} & 33.16\gain{gainup}{+10.92} & 0.091\gain{gainup}{-.095} \\
\arrayrulecolor{gray!35}\midrule\arrayrulecolor{black}
NoDrift3R~\cite{sun2026nodrift3r} & 25.09 & 0.142 & 26.89 & 0.110 & 24.51 & 0.124 & 24.99 & 0.123 \\
\quad + color solve & 27.25\gain{gainup}{+2.16} & 0.157\gain{gaindown}{+.015} & 33.16\gain{gainup}{+6.27} & 0.084\gain{gainup}{-.026} & 39.84\gain{gainup}{+15.33} & 0.033\gain{gainup}{-.091} & 36.09\gain{gainup}{+11.10} & 0.053\gain{gainup}{-.070} \\
\arrayrulecolor{gray!35}\midrule\arrayrulecolor{black}
ZipSplat~\cite{zipsplat} & 27.69 & 0.121 & 29.96 & 0.090 & 27.50 & 0.108 & 28.05 & 0.098 \\
\quad + color solve & 28.49\gain{gainup}{+0.80} & 0.138\gain{gaindown}{+.017} & 33.67\gain{gainup}{+3.71} & 0.088\gain{gainup}{-.002} & 34.85\gain{gainup}{+7.36} & 0.075\gain{gainup}{-.033} & 34.30\gain{gainup}{+6.25} & 0.075\gain{gainup}{-.024} \\
\arrayrulecolor{gray!35}\midrule\arrayrulecolor{black}
\textbf{VCSplat (Ours)} & 27.42 & 0.138 & 32.47 & 0.086 & 34.97 & 0.057 & 33.13 & 0.070 \\
\bottomrule
\end{tabular*}
\end{table*}

\begin{table*}[t]
\centering
\small
\caption{Cross-dataset generalization on Mip-NeRF 360.
For PSNR, SSIM, and LPIPS, the \colorbox{firstcolor}{\textbf{best}}, \colorbox{secondcolor}{second}, and \colorbox{thirdcolor}{third} results are shaded.
$^\dagger$Uses its RealEstate10K 24-view checkpoint.
}
\label{tab:supp_mip}
\setlength{\tabcolsep}{4pt}
\begin{tabular*}{\textwidth}{@{\extracolsep{\fill}} l ccccccccc}
\toprule
& \multicolumn{3}{c}{8 views} & \multicolumn{3}{c}{16 views} & \multicolumn{3}{c}{24 views} \\
\cmidrule(lr){2-4} \cmidrule(lr){5-7} \cmidrule(lr){8-10}
Method & PSNR$\uparrow$ & SSIM$\uparrow$ & LPIPS$\downarrow$ & PSNR$\uparrow$ & SSIM$\uparrow$ & LPIPS$\downarrow$ & PSNR$\uparrow$ & SSIM$\uparrow$ & LPIPS$\downarrow$ \\
\midrule
DA3~\cite{lin2025da3} & \third{21.58} & 0.630 & \third{0.238} & 22.79 & 0.669 & 0.205 & 22.97 & 0.678 & 0.201 \\
YoNoSplat~\cite{ye2026yonosplat} & 20.02 & 0.518 & 0.330 & 20.19 & 0.515 & 0.340 & 20.35 & 0.521 & 0.339 \\
F4Splat$^\dagger$~\cite{kim2026f4splat} & 18.79 & 0.486 & 0.374 & 19.68 & 0.520 & 0.342 & 19.68 & 0.523 & 0.346 \\
NoDrift3R~\cite{sun2026nodrift3r} & \second{21.87} & \second{0.663} & \second{0.233} & \third{23.35} & \second{0.713} & \first{0.190} & \third{23.69} & \second{0.730} & \first{0.181} \\
ZipSplat~\cite{zipsplat} & \first{22.50} & \third{0.650} & \first{0.226} & \second{23.64} & \third{0.682} & \third{0.202} & \second{24.13} & \third{0.697} & \third{0.190} \\
\textbf{VCSplat (Ours)} & 21.23 & \first{0.678} & 0.240 & \first{23.94} & \first{0.747} & \second{0.197} & \first{24.71} & \first{0.770} & \second{0.183} \\
\bottomrule
\end{tabular*}
\end{table*}

\subsection{Gaussian Geometry Decoder}
\label{sec:supp_decoder}

\begin{figure}[t]
\centering
\includegraphics[width=0.9\columnwidth]{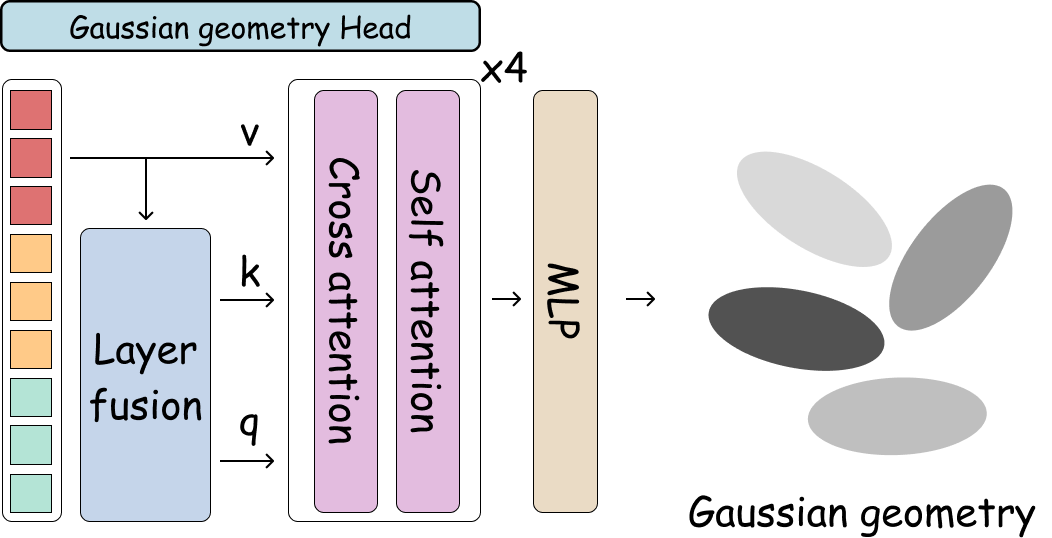}
\caption{Architecture of the Gaussian geometry head.}
\label{fig:supp_decoder}
\end{figure}

\Cref{fig:supp_decoder} shows the Gaussian geometry head of Sec.~3.3 of the main paper.
We take this architecture from ZipSplat~\cite{zipsplat}.
Unlike ZipSplat, the head predicts only the Gaussian positions, scales, rotations, and opacities, without colors.
The colors are computed by the color solver of Sec.~3.2 of the main paper.

\section{Additional Results}
\label{sec:supp_results}

\subsection{Context and Target Views on RealEstate10K}
\label{sec:supp_plug_re10k}

\Cref{tab:supp_plug_re10k} reports additional plug-and-play results on RealEstate10K, complementing the DL3DV results in Sec.~4.3 of the main paper.
As on DL3DV, every baseline reproduces its own context views no better than the unseen target views.
Replacing only the colors with our solve raises target PSNR for every baseline with both 6 and 24 views, and the gain is larger with 24 views as more observations constrain each Gaussian.
The context views improve by a much larger margin in both PSNR and LPIPS.
Target LPIPS improves with 24 views for every baseline, while with 6 views it becomes slightly worse for all baselines except DA3.
The benefit of the solve therefore is not specific to DL3DV and carries over to RealEstate10K.

\subsection{Cross-Dataset Generalization}
\label{sec:supp_cross}

Like the ACID results in Sec.~4.2 of the main paper, \cref{tab:supp_mip} evaluates generalization to a dataset not seen in training, here Mip-NeRF 360~\cite{barron2022mipnerf360}.
We use six scenes (bicycle, bonsai, counter, garden, kitchen, and room).
For each scene, we take a local window of the 64 frames nearest to frame 0 in camera position and viewing direction.
Context views are chosen by farthest-point sampling inside the window, with the 8 views contained in the 16 and the 16 in the 24.
Eight target views are taken from the remaining frames of the window and are never context views.
Images are $252\times252$, targets are LM-aligned, and each method uses its native colors.
All methods use the same checkpoints as in the main tables, without additional training on Mip-NeRF 360.
Ours is the best in SSIM with all view counts and in PSNR with 16 and 24 views, and its margin over ZipSplat grows with the number of views.

\begin{table*}[t]
\centering
\footnotesize
\caption{Pose-free novel view synthesis with additional baselines on RealEstate10K and DL3DV, following the protocol of Sec.~4.1 of the main paper.
For PSNR, SSIM, and LPIPS, the \colorbox{firstcolor}{\textbf{best}}, \colorbox{secondcolor}{second}, and \colorbox{thirdcolor}{third} results are shaded.
\#GS is the mean number of Gaussians a method outputs per scene, including those with near-zero opacity.
$^*$Uses ground-truth intrinsics.
$^\dagger$Not trained on DL3DV.
}
\label{tab:supp_posefree}
\setlength{\tabcolsep}{2pt}
\begin{tabular*}{\textwidth}{@{\extracolsep{\fill}} l cccc cccc cccc}
\toprule
& \multicolumn{4}{c}{6 views} & \multicolumn{4}{c}{12 views} & \multicolumn{4}{c}{24 views} \\
\cmidrule(lr){2-5} \cmidrule(lr){6-9} \cmidrule(lr){10-13}
Method & \#GS & PSNR$\uparrow$ & SSIM$\uparrow$ & LPIPS$\downarrow$ & \#GS & PSNR$\uparrow$ & SSIM$\uparrow$ & LPIPS$\downarrow$ & \#GS & PSNR$\uparrow$ & SSIM$\uparrow$ & LPIPS$\downarrow$ \\
\midrule
\rowcolor{gray!10}\multicolumn{13}{l}{\textit{RealEstate10K}} \\
DA3~\cite{lin2025da3} & 1.52M & 22.05 & 0.781 & 0.202 & 3.05M & 22.98 & 0.811 & 0.178 & 6.10M & 23.40 & 0.822 & 0.172 \\
YoNoSplat~\cite{ye2026yonosplat} & 216K & \third{25.93} & \third{0.865} & \second{0.137} & 398K & \third{27.15} & \third{0.890} & \third{0.117} & 716K & \third{27.71} & \third{0.902} & \third{0.108} \\
Off The Grid~\cite{moreau2026offthegrid} & 230K & 20.62 & 0.713 & 0.252 & 461K & 21.82 & 0.750 & 0.220 & 922K & 22.14 & 0.762 & 0.211 \\
C3G$^*$~\cite{an2026c3g} & 2K & 19.92 & 0.635 & 0.343 & 2K & 20.30 & 0.647 & 0.330 & 2K & 20.44 & 0.653 & 0.326 \\
EcoSplat$^*$~\cite{park2026ecosplat} & 157K & 20.17 & 0.665 & 0.354 & 315K & 20.46 & 0.678 & 0.338 & 629K & 20.00 & 0.666 & 0.348 \\
F4Splat~\cite{kim2026f4splat} & 393K & 23.43 & 0.792 & 0.190 & 786K & 24.23 & 0.816 & 0.168 & 1.57M & 24.44 & 0.821 & 0.162 \\
AirSplat~\cite{bui2026airsplat} & 381K & 21.16 & 0.737 & 0.220 & 762K & 22.19 & 0.764 & 0.190 & 1.52M & 22.93 & 0.778 & 0.175 \\
NoDrift3R~\cite{sun2026nodrift3r} & 301K & 25.09 & 0.851 & 0.142 & 602K & 26.29 & 0.880 & 0.119 & 1.20M & 26.89 & 0.893 & 0.110 \\
ZipSplat~\cite{zipsplat} & 62K & \first{27.69} & \second{0.883} & \first{0.121} & 124K & \second{29.27} & \second{0.909} & \first{0.099} & 249K & \second{29.96} & \second{0.920} & \second{0.090} \\
\textbf{VCSplat (Ours)} & 95K & \second{27.42} & \first{0.884} & \third{0.138} & 191K & \first{30.77} & \first{0.928} & \second{0.101} & 381K & \first{32.47} & \first{0.946} & \first{0.086} \\
\midrule
\rowcolor{gray!10}\multicolumn{13}{l}{\textit{DL3DV}} \\
DA3~\cite{lin2025da3} & 1.52M & 24.30 & 0.817 & 0.150 & 3.05M & 23.56 & 0.792 & 0.169 & 6.10M & 22.90 & 0.772 & 0.186 \\
YoNoSplat~\cite{ye2026yonosplat} & 212K & 24.99 & 0.816 & 0.150 & 360K & 23.43 & 0.767 & 0.193 & 616K & 22.70 & 0.743 & 0.215 \\
Off The Grid~\cite{moreau2026offthegrid} & 230K & 20.74 & 0.687 & 0.226 & 461K & 19.58 & 0.619 & 0.278 & 922K & 19.42 & 0.607 & 0.288 \\
C3G$^*$~\cite{an2026c3g} & 2K & 18.13 & 0.469 & 0.441 & 2K & 15.43 & 0.380 & 0.588 & 2K & 14.51 & 0.352 & 0.629 \\
EcoSplat$^{*\dagger}$~\cite{park2026ecosplat} & 157K & 19.28 & 0.555 & 0.405 & 315K & 15.32 & 0.371 & 0.562 & 629K & 13.55 & 0.298 & 0.622 \\
F4Splat$^\dagger$~\cite{kim2026f4splat} & 393K & 22.22 & 0.709 & 0.217 & 786K & 18.08 & 0.513 & 0.397 & 1.57M & 16.80 & 0.459 & 0.442 \\
AirSplat~\cite{bui2026airsplat} & 381K & 20.58 & 0.657 & 0.233 & 762K & 20.57 & 0.634 & 0.249 & 1.52M & 20.75 & 0.631 & 0.252 \\
NoDrift3R~\cite{sun2026nodrift3r} & 301K & \third{25.04} & \third{0.824} & \second{0.139} & 602K & \third{24.33} & \third{0.795} & \second{0.154} & 1.20M & \third{24.51} & \third{0.798} & \second{0.153} \\
ZipSplat~\cite{zipsplat} & 62K & \second{26.12} & \second{0.835} & \first{0.131} & 124K & \second{25.12} & \second{0.802} & \first{0.151} & 249K & \second{25.05} & \second{0.804} & \first{0.151} \\
\textbf{VCSplat (Ours)} & 95K & \first{26.30} & \first{0.845} & \third{0.142} & 191K & \first{26.37} & \first{0.835} & \third{0.156} & 381K & \first{26.58} & \first{0.845} & \third{0.155} \\
\bottomrule
\end{tabular*}
\end{table*}

\subsection{Additional Pose-Free Baselines}
\label{sec:supp_posefree}

\Cref{tab:supp_posefree} extends the comparison in Sec.~4.2 of the main paper with additional pose-free FF-3DGS methods, including Off The Grid~\cite{moreau2026offthegrid}, C3G~\cite{an2026c3g}, EcoSplat~\cite{park2026ecosplat}, and AirSplat~\cite{bui2026airsplat}.
As in Sec.~4.1 of the main paper, all methods use their publicly released checkpoints without test-time optimization.

\paragraph{Additional baselines.}
Off The Grid~\cite{moreau2026offthegrid} builds on a VGGT encoder and detects Gaussian primitives with a convolutional decoder instead of placing one Gaussian per pixel.
C3G~\cite{an2026c3g} learns a compact representation with about 2K Gaussians placed in informative regions of the scene.
EcoSplat~\cite{park2026ecosplat} adds a training stage to a pose-free model so that a single scalar controls the number of Gaussians at inference.
AirSplat~\cite{bui2026airsplat} builds on DA3, aligns the predicted cameras with the predicted geometry during training, and removes inconsistent Gaussians through their opacity.

\paragraph{Results.}
\Cref{tab:supp_posefree} extends the comparison on RealEstate10K and DL3DV to additional pose-free methods. VCSplat achieves higher PSNR and SSIM than all four methods on both datasets with 6, 12, and 24 context views.

\section{Limitations and Future Work}
\label{sec:supp_limit}

\paragraph{Limitations.}
Each Gaussian uses a single set of SH coefficients across all context images. In unconstrained photo collections, the same surface can appear different even from similar viewing directions because exposure, white balance, or illumination varies across photographs. Our color model has limited ability to account for these image-specific changes. The solve also relies on the camera poses predicted by the visual foundation model. When pose errors project Gaussians onto incorrect pixels, the solver estimates colors from misaligned observations, and updating colors alone cannot correct the underlying misalignment. Finally, each PCG iteration processes the Gaussian--pixel contributions across all context views. As the number of input views grows, this increases the cost of the solve.

\paragraph{Future work.}
For in-the-wild photo collections, we could extend the image formation model with per-image exposure and white-balance parameters while sharing Gaussian colors across photographs. The differentiable solve could also support refinement of the predicted cameras when the input views are poorly aligned. 
\begin{figure*}[p]
\centering
\includegraphics[width=\textwidth]{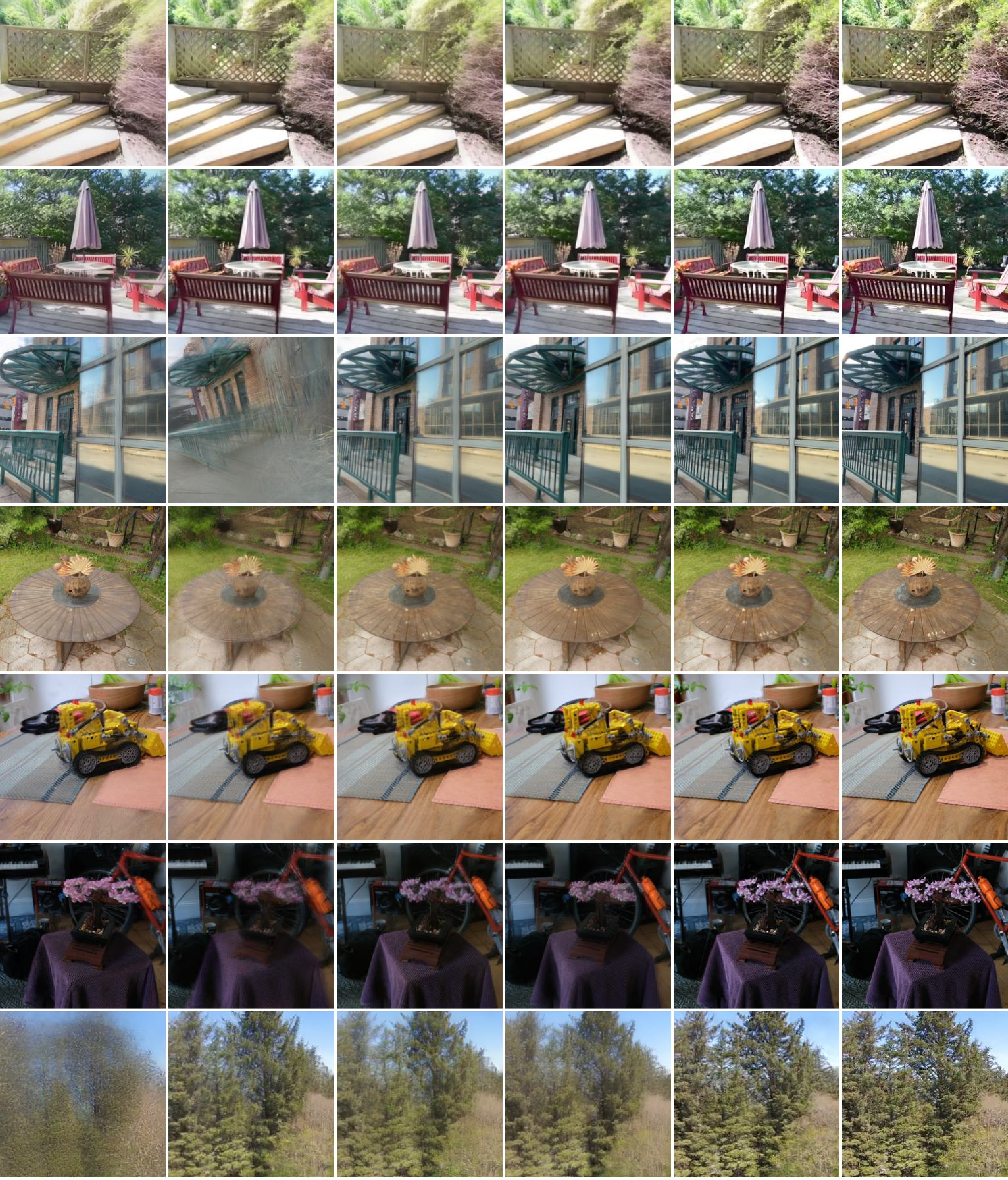}\\[1pt]
{\setlength{\tabcolsep}{0pt}%
\begin{tabular*}{\textwidth}{@{}*{6}{>{\centering\arraybackslash}p{0.166667\textwidth}}@{}}
 {\footnotesize DA3~\cite{lin2025da3}} & {\footnotesize YoNoSplat~\cite{ye2026yonosplat}} & {\footnotesize NoDrift3R~\cite{sun2026nodrift3r}} & {\footnotesize ZipSplat~\cite{zipsplat}} & {\footnotesize VCSplat (Ours)} & {\footnotesize GT}\\
\end{tabular*}}
\caption{Qualitative comparison of novel-view synthesis using 24 context views on RealEstate10K, ACID, Mip-NeRF 360, and DL3DV.}
\label{fig:supp_qual_mip}
\end{figure*}

\end{document}